\documentclass[sigconf]{acmart}
\AtBeginDocument{%
  }

\setcopyright{cc}
\setcctype{by}
\copyrightyear{2026}
\acmYear{2026}
\acmDOI{}
\acmConference[CODS 2026]{ACM IKDD CODS 2026}{December 13--16, 2026}{Gandhinagar, India}
\acmISBN{}

\usepackage{algorithm}
\usepackage{tabularx}
\usepackage{booktabs}
\usepackage{multirow}
\usepackage{makecell}
\usepackage{xcolor} %
\usepackage[table]{xcolor}
\definecolor{lightgreen}{RGB}{225, 245, 225} %
\definecolor{lightred}{RGB}{250, 220, 220}   %
\usepackage{graphicx}

\begin{document}

\title{From ICL to SFT: Rethinking Workload-Adapted Enterprise NL-to-SQL with Fine-Tuned SLMs}

\author{Ayush Agarwal}
\affiliation{%
  \institution{TCS Research}
  \city{Pune}
  \country{India}
}
\email{ayush.agarwal10@tcs.com}

\author{Ashish Talreja}
\authornote{Work done while interning at TCS Research, Pune, India.}
\affiliation{%
  \institution{IISER Pune}
  \city{Pune}
  \country{India}
}
\email{talrejaa8@gmail.com}

\author{Manasi Patwardhan}
\affiliation{%
  \institution{TCS Research}
  \city{Pune}
  \country{India}
}
\email{manasi.patwardhan@tcs.com}
\author{Sunita Sarawagi}
\affiliation{%
  \institution{IIT Bombay}
  \city{Mumbai}
  \country{India}
}
\email{sunita@iitb.ac.in}

\renewcommand{\shortauthors}{Agarwal et al.}

\begin{abstract}
  Large Language Models (LLMs) have significantly advanced natural language to SQL (NL-to-SQL) capabilities, enabling intuitive database interfaces. Enterprise databases present a unique setting in that they contain rich logs of historical NL-SQL queries, commonly referred to as the database \emph{workload} that could be leveraged to boost the NL-to-SQL capabilities of LLMs. However, due to limited availability of labeled workload data, In-Context Learning (ICL) with proprietary LLMs has emerged as the dominant approach in the literature. In this work, we challenge this reliance on ICL by exploring the efficacy of fine-tuning open-source, task-aware Small Language Models (SLMs) directly on the available workload. Our findings demonstrate that Vanilla Supervised Fine-Tuning (SFT) with SLMs over workload, with and without augmentation of LLM-generated synthetic data, matches few-shot ICL with an LLM while reducing inference latency substantially. We thus propose a compelling, robust, and efficient alternative to proprietary LLMs for workload-adapted NL-to-SQL task.
\end{abstract}

\ccsdesc[500]{Information systems~Structured Query Language}
\ccsdesc[500]{Computing methodologies~Natural language processing}
\ccsdesc[300]{Information systems~Data management systems}
\keywords{Databases, NL-to-SQL, Enterprise Database Workload}

\maketitle
{\renewcommand\thefootnote{}\footnotetext{This is the authors' accepted version of the work, to appear in ACM IKDD CODS 2026.}}

\section{Introduction}
For modern enterprises, databases (DBs) have become ubiquitous in collecting, managing, and retrieving important business information for every decision-making need. These DBs often have SQL query logs collected over time, referred to as the SQL Workload, which provide valuable insights into the kinds of queries likely to be fired on the DB in the future. 
LLM advancements with their NL2SQL translation capabilities have enabled natural language (NL) based interfaces as the way forward to interact with enterprise databases, thereby simplifying, speeding-up, and democratizing database access \citep{A_Survey_of_Text-to-SQLintheEraofLLMs,liu-etal-2025-uncovering, shao-etal-2025-enhancing}. However, little exploration has been done to harness the labeled SQL workload, to leverage NL2SQL systems for upcoming NL queries,  which reflects a realistic setting for enterprise DBs.

Early NL-to-SQL attempts utilized the workload to construct a Query Fragment Graph to infer join paths and map keywords of unseen queries \citep{BridgesemanticgapQueryLogs}.   %
Given the scarce nature of the labeled query workload for a DB %
, as opposed to model training requiring large DB-specific annotated data, \citep{pmlrpatil23a}
recently LLM-based  In-Context Learning (ICL) has become an obvious choice to utilize the workload .  For example, \citet{vaidya2025tailorsqlnl2sqltailoredquery} \citet{RAGnl2sqlQueryCapsules} and \citet{cook2025continuallearningdomainknowledge} leverage retrieval-augmented generation (RAG) to inject historical query contexts, and various granular knowledge-snippets and templates into the LLM augmented SQL generation pipelines. While useful, the primary bottleneck of these approaches is their latency and cost (due to multiple LLM calls) which renders them impractical for robust, large-scale enterprise deployment. 

Recently  developed NL2SQL task-specific SLMs, like Qwen-Coder-Instruct \cite{qwen25codertechnicalreport},  Arctic-Text2SQL-R1\cite{arcticText2SQLR1SR} and OmniSQL\cite{omnisql},  perform at par with latest proprietary LLMs in their zero-shot inference  setting %
, while being more than 100x faster than ICL with LLMs.
However, their cross-domain performance for low-resource unseen database domains remains questionable\citep{BirdSQL, spider2}. Motivated by this, we question 
the dominance of ICL approaches in the workload setting. Concretely, we attempt to answer the following question: %
\textbf{Given an enterprise database schema and its scarce labeled workload, can fine-tuned task-aware SLMs provide a competitive workload adaptation alternative, thereby allowing to benefit from the reduced cost and latency gains?}

We simulate a scarce labeled workload setting, by using the real-world 14 databases of BirdBench-dev set \cite{BirdSQL} and seed and dev sets of Science Benchmark \cite{ScienceBenchmark}. We create 50:50 random splits of the small amount of NL-SQL pairs belonging to each of the database. One of the splits serves as the workload and the other as the test set. 
With this simulated workload setting, we leverage %
the workload of a DB %
for the unseen queries of that DB  %
, using distinct LLMs and SLMs  and distinct learning paradigms including
In-Context Learning (ICL) and Supervised Finetuning (SFT).  %
These different settings are evaluated using execution accuracy as the primary and latency as the secondary  metric for the unseen test queries, which follow a similar distribution to the workload. %
The following are the main contributions of our work: %
\begin{enumerate}

\item{Through experiments on 14 enterprise databases under a simulated scarce-workload setting (\S~\ref{sec:exp}), we find that in contrast to the previously reported reliance on high latency ICL with LLMs, even with scarce amount of labeled workload data, controlled finetuning of task-aware SLM perform better or at-par to ICL with LLM on unseen test queries (\S~\ref{sec:rnd}), at very low inference latencies ($\approx$1 sec.) and average training time ($\approx$85 sec. per epoch of 100 workload samples).}

\item{We also show that distilling LLM knowledge into SLMs via workload-aware synthetic data generation enables SLMs to outperform LLMs on some of these databases (\S~\ref{sec:rnd}).}

\item{Considering the scenario of scarcity of labeled workload data, we devise a strategy of hyperparameter tuning for SFT training of SLMs (\S~\ref{subsec:hyper_tuning_strategy}) using a \emph{retention set}, which is a sub-set of the cross-domain task-specific pre-training set.}

\end{enumerate}

\section{Problem Formulation}%
We formalize the enterprise problem as follows. $D$ is the database schema for an enterprise database, which consists of $D=\{t,c,v\}$, i.e. list of tables($t$), columns($c$) in each table and their example values or value range($v$). Let $W=\{(x_i^w, y_i^w)\}_{i=1}^n$ represent the historical labeled query workload on the database $DB$, consisting of $n$ NL-SQL exemplars, which are very few in number, due to the cognitive load and cost associated with either generating domain specific natural language query annotations from scratch or rectifying the LLM generated natural language queries for the workload SQL queries. Moreover, such scarcity can arise from privacy/security constraints or limited logging of SQLs.  We aim to test the various suited mapping functions $f : (x^{test},D, W) \rightarrow {y}^{test}$, %
where $x^{test}$ is an unseen natural language question posed on the database %
$y^{test}$ is its gold SQL %
 such that $f$ is evaluated over the execution accuracy on such unseen test queries.

We consider the following set-of possible model class(LLM and SLM) and learning paradigms suited to represent $f$:

(i) \textbf{In-Context Learning with LLMs:} For each test question $x^{test}$, retrieve  $W^{ret}\subset W$ of relevant few-shot NL-SQL pairs from the workload \& provide them to the LLM $\theta'$ for in-context learning.
\begin{equation}
    W^{ret} = R(x^{test},W);        \hat{y}^{test}=\theta'(x^{test}, D, W^{ret})
\end{equation}

(ii) \textbf{Supervised Fine-tuning(SFT) of SLMs on the workload:} Perform standard fine-tuning of smaller LM  $\theta$ using the workload and then generate SQL with the updated model for the test query.
\begin{equation}
    \theta^* = \arg\min_{\theta} \mathcal{L}(D,W;\theta); \quad \hat{y}^{test}=\theta^*(x^{test},D)
\end{equation}

(iii) \textbf{Supervised Fine-tuning(SFT) with Augmented Synthetic Data on the workload:} 
Generate synthetic data %
with an LLM $\theta'$, taking into account the workload  and schema distribution and use it to augment the workload data to fine-tune the SLM $\theta$ . Subsequently perform inference with the updated model.
\begin{equation}
    W^{syn} = \theta'(D,W); W^* = W \cup W^{syn}    
\end{equation}
\begin{equation}
    \theta^* = \arg\min_{\theta} \mathcal{L}(D,W^*;\theta);     \hat{y}^{test}=\theta^*(x^{test},D)
\end{equation}
\section{Experimental Design}\label{sec:exp}

\subsection{Approaches to Workload-Adaptation} 
We provide details on chosen model class and learning paradigms:
\subsubsection{In-context Learning (ICL)}
\label{subsubsec:icl-method}
We retrieve the top-$k$ relevant NL-SQL pairs from the workload to serve as few-shot exemplars for a test query $x^{test}$, by adapting the retrieval mechanism of \cite{patwardhan2025retrievalaugmentationdomainknowledge}. 
To rank workload queries, we propose an efficient sub-string based semantic similarity match as opposed to the baseline global semantic matching. For our sub-string based approach, we first generate embeddings for all contiguous sub-strings of both $x^{test}$ and the each of the workload queries $x^w$. For every sub-string in $x^{test}$, we identify its best-matching counterpart in $x^w$ based on cosine similarity. Finally, we find the product of all such chosen cosine similarities to compute the overall relevance score of a test query with a workload query. Alternatively, for the global semantic matching (base-retrieval), we compute sentence embeddings of the test NL query $x^{test}$ and available workload queries $\{{x^w}\}_{i=1}^n $ as a whole, and perform cosine similarity to retrieve the top-k queries as relevant few-shots. A sub-string based match serves better over global similarity, as it  allows matches between the phrases depicting similar domain and formulaic concepts embedding within the queries. (Empirical results for effectiveness provided in \S~\ref{sec:icl_retrieval_comparison}). 

We generate SQL using ICL with the prompt structure detailed in Table \ref{tab:ICLprompt}. It provides the database schema—represented as DDL statements with column metadata—and $k$ retrieved few-shot pairs. The model is instructed to generate a Chain-of-Thought (CoT) followed by the final SQL query, utilizing specific tags to facilitate regex-based parsing.

\begin{table}[]
\caption{ICL-based Prompt for SQL Generation}
\centering
\small %
\label{tab:ICLprompt}
\begin{tabularx}{\columnwidth}{X} %
\hline
\textbf{System Prompt:} \\ \hline
You are a senior data analyst who expertise at structural query language (SQL). Given a natural language question (NLQ) made by front end employees along with its relevant few-shot NLQ-SQL pairs for a targeted database schema, you are asked to generate first chain-of-thoughts that would have assisted in translating this question into its SQLite query with detailed explanation. Subsequently generate SQL. Utilise the few-shots if and only if they are relevant, else ignore them. \\
\textbf{Important Note}: \\
Provide the Chain of thoughts within ```cot\textbackslash n...''' and the SQL within ```sql\textbackslash n...''' tags, and do not provide anything else. \\ \hline
\textbf{User Prompt:} \\ \hline
\textbf{Database Information:} \\
SQL have to be synthesized on the following database schema. The schema is specified in CREATE TABLE commands for each table in the database with corresponding column name, datatype of the column and optional column description, column value description and column value range. \\
\textbf{Database Schema} \\
\texttt{CREATE TABLE products (} \\
\texttt{~~ProductID Integer -- Product ID. Values Range: (1, 630)} \\
\texttt{~~Description Text -- Description. Possible Values: (CNG, Mix, STK, LPG, Cash, Tuky, nov.));} \\
\texttt{CREATE TABLE(...} \\
\textbf{Relevant Few-Shot Examples:} \\
Few-Shot NLQ 1: Who is the top spending customer and how much is the average price per single item purchased by this customer? What currency was being used? \\
Few-Shot SQL 1: \texttt{SELECT T2.CustomerID, SUM(T2.Price / T2.Amount), T1.Currency FROM customers AS T1 INNER JOIN transactions\_1k AS T2 ON T1.CustomerID = T2.CustomerID WHERE T2.CustomerID = (SELECT CustomerID FROM yearmonth ORDER BY Consumption DESC LIMIT 1) GROUP BY T2.CustomerID, T1.Currency} \\
\addlinespace
Few-Shot NLQ 2: For the customers who paid in the euro, what is their average total price of the transactions? \\
Few-Shot SQL 2: \texttt{SELECT AVG(T1.Price) FROM transactions\_1k AS T1 INNER JOIN gasstations AS T2 ON T1.GasStationID = T2.GasStationID INNER JOIN customers AS T3 ON T1.CustomerID = T3.CustomerID WHERE T3.Currency = 'EUR'} \\
\addlinespace
Few-Shot NLQ 3: What is the average total price of the transactions taken place in gas stations in the Czech Republic? \\
Few-Shot SQL 3: \texttt{SELECT AVG(T1.Price) FROM transactions\_1k AS T1 INNER JOIN gasstations AS T2 ON T1.GasStationID = T2.GasStationID WHERE T2.Country = 'CZE'} \\
\addlinespace
\textbf{Test Sample:} \\
Test NLQ: What is the average total price of the transactions taken place in January, 2012? \\
Chain-of-Thoughts: \\ \hline
    \end{tabularx}
\end{table}

\subsubsection{Supervised Finetuning of SLMs}
\label{subsubsec:sft-method}

We perform SFT on the SLMs using a standard causal language modeling objective. To augment the training data with explicit reasoning steps, we first query the SLM to generate synthetic reasoning traces $r^w$ for each entry in the workload. These traces serve as the ground-truth CoT, bridging the semantic gap between the natural language intent and the final SQL and are essential to follow the regular generation style for which these SLMs are trained. During training, we construct a single sequence by concatenating the database schema $D$, the natural language query $x^w$, the synthetic reasoning $r^w$, and the gold SQL $y^w$. The model is optimized to maximize the likelihood of the target tokens ($r^w$ and $y^w$) conditioned on the inputs, using the cross-entropy loss function defined in Equation \ref{eq:SFTloss}, where $\theta$ represents the trainable parameters of the SLM and the expectation is computed over the augmented training dataset $\mathcal{D}$. The terms $r^w_{<i}$ and $y^w_{<k}$ refer to the sequence of tokens present prior to $i$-th and $k$-th tokens in $r^w$ and $y^w$, respectively.
\begin{equation}
\label{eq:SFTloss}
\begin{split}
\mathcal{L}(\theta) = - \mathbb{E}_{(x^w, r^w, y^w) \sim \mathcal{D}} \bigg[ & \sum_{i=1}^{|r^w|} \log P_\theta(r^w_i \mid D, x^w, r^w_{<i}) \\
& + \sum_{k=1}^{|y^w|} \log P_\theta(y^w_k \mid D, x^w, r^w, y^w_{<k}) \bigg]
\end{split}
\end{equation}

\subsubsection{Synthetic-aware SFT Tuning of SLMs}
\label{subsubsec:sft-synth-method}

\begin{table*}[!h]
\centering
\small
\renewcommand{\arraystretch}{1.2} %
\begin{tabularx}{\textwidth}{@{}X@{\hspace{3em}}X@{}}
\toprule

\multicolumn{1}{c}{\textbf{PROMPT 1: SYNTHETIC SQL GENERATION}} & \multicolumn{1}{c}{\textbf{PROMPT 2: NATURAL LANGUAGE QUESTION GENERATION}} \\
\midrule
\textbf{SYSTEM:} You are a senior data analyst who expertise at structural query language (SQL). \newline
\textbf{USER:} \newline
Context of the task:\newline
Compositional Structure of an SQL Query:
A SQL query is composed of a series of clauses, each serving a distinct purpose in the retrieval and manipulation of data. This can include: SELECT, FROM, WHERE, GROUP BY, HAVING, ORDER BY clauses. These clauses are combined to form a complete query, and their arrangement and the expressions within them define the query's specific operation. This inherent modularity is a key aspect of SQL's compositional structure.\newline
Abstract Syntax Tree (AST): An Abstract Syntax Tree (AST) is a hierarchical tree representation of the syntactic structure of a SQL. It breaks down the query into its constituent parts, with each node in the tree representing a component of the query, such as a clause, an operator, a function, or an identifier (like a table or column name). The AST thus characterizes the compositional structure of a SQL query by explicitly mapping out the relationships between its different components.\newline
Compositional Similarity in SQL: The difference between the ASTs of two SQL queries serves as a quantitative measure of their compositional similarity. We use the tree edit distance to quantify this.
Schema Distribution: Key-value pairs expressing the frequency of table\_name.column\_name present in the entire SQL Workload for the database.\newline
Task: Given an SQL query, your task is to utilise the database schema and generate [K] compositionally SIMILAR SQLs, but keep their table and column names following the schema distribution provided with the database. Each generated SQL must be within \texttt{sql} tags.\newline 
Relevant Inputs:\newline 
Original SQL Query: [Original SQL] \newline
Complete Database Schema: [Database Schema] \newline
Schema Distribution: [Schema Distribution] \newline
Required SQL: \newline
\textbf{ASSISTANT:}
&
\textbf{SYSTEM:} You are a senior data analyst who expertise at structural query language (SQL). \newline
Task: Given the Database Schema and an SQL on the database, generate its corresponding Natural Language Question (NLQ) which accurately reflects the intent and structure of the SQL query. You will be shown an example for this task. Utilise it to learn the task and generate NLQ for a new SQL query. \newline
Important notes: \newline
1. You can generate a maximum of [K] NLQs for each SQL query. \newline
2. Each NLQ can be paraphrased differently but should be semantically similar and reflect the same intent as the SQL query. \newline
3. Provide each NLQ within \texttt{<question>} and \texttt{</question>} tags. \newline
4. Utilise the hints provided to generate NLQs for the SQL that are more semantically meaningful and understandable by leveraging their column value descriptions and domain understanding. \newline
Database Schema: [Database Schema] \newline
\textbf{USER:} \newline
Example: \newline
SQL Query: [Gold SQL] \newline
Hints: [Evidence] \newline
Natural Language Question: \newline
\textbf{ASSISTANT:} \newline
[Example NLQ] \newline
\textbf{USER:} \newline
Test Sample: \newline
SQL Query: [Generated SQL] \newline
Hints: [Hints] \newline
Natural Language Question: [NLQ]\newline
\textbf{ASSISTANT:} \\

\specialrule{1pt}{2pt}{2pt} 

\multicolumn{1}{c}{\textbf{PROMPT 3: RELEVANCE BASED SAMPLE FILTERING}} & \multicolumn{1}{c}{\textbf{PROMPT 4: CHAIN-OF-THOUGHT \& SQL GENERATION}}\\
\midrule
\textbf{SYSTEM:} You are a senior data analyst who expertise at structural query language (SQL). \newline
\textbf{USER:} \newline
Task: Given a set of semantically similar Natural Language Questions (NLQs) for a database query, evaluate if these questions collectively represent a practically useful information need that real users would want to know about in this domain. In other words, they should have business value and practical utility over this domain. \newline
Important notes: \newline
1. Provide just a single answer in 'YES/NO' within \texttt{<evaluation>} and \texttt{</evaluation>} tags without any explanation. \newline
2. Consider if the information being asked would be valuable to actual users of this database system.\newline
Relevant Inputs: \newline
Database Schema: [Database Schema] \newline
Natural Language Questions: \newline
[1. NLQ 1] \newline
[2. NLQ 2] ...\newline
Required Evaluation: \newline
\textbf{ASSISTANT:}
&
\textbf{SYSTEM:} You are a senior data analyst who expertise at structural query language (SQL). \newline
\textbf{USER:}\newline
Task: Given a database's schema, your task is to translate a natural language question into an executable SQLite query, by providing a detailed step-by-step reasoning trace and subsequently generating SQL. You will be shown an example for this task. Utilise it to learn the task and generate a COT and SQL for a new NLQ. \newline
Important Note: \newline
Provide the Chain of thoughts within \texttt{cot} tags and the SQL within \texttt{sql} tags, and do not provide anything else. \newline
Database Schema: [Database Schema] \newline
Natural Language Question: [Example NLQ] \newline
Chain-of-Thoughts: \newline
\textbf{ASSISTANT:} \newline
[Example Chain-of-Thought] \newline
\textbf{USER:} \newline
Natural Language Question: [Target NLQ] \newline
Chain-of-Thoughts: \newline
\textbf{ASSISTANT:}\\

\bottomrule
\end{tabularx}
\caption{Prompt templates utilized for synthetic workload generation, natural language question translation, relevance-based filtering, and Chain-of-Thought \& SQL generation.}
\label{tab:synthetic_prompts_all}
\end{table*}

Our work targets a realistic enterprise setting where only a small amount of labeled workload data is available. In these low-data regimes, %
performance of downstream tasks is strongly influenced by scaling of the size of the fine-tuning data \cite{hernandez2021scaling, ICLR2024_c2ad2898, DBLP:conf/iclr/Isik00PVK25}.%
Prior work further suggests that adding synthetic training data can be beneficial for NL-to-SQL task: it can expand paraphrastic coverage of user intents \cite{omnisql}, increase structural diversity to better handle unseen query patterns \cite{Pan2026EvolSQLSE}, and improve robustness under distribution shift \cite{drspider}. This motivates a systematic synthetic data generation  to augment limited workload supervision with diverse yet domain-relevant NL–SQL pairs.

We design the generation process with the goal of ensuring that synthetic samples should (a) reflect the usage frequency and access patterns of the database schema, and (b) capture similar structural complexity and logical intent between natural language questions and SQL queries observed in the workload, while also introducing diversity. For the $1^{st}$ objective, we provide table-column distribution of the workload in-context of the LLM while creating synthetic SQLs. For the $2^{nd}$ objective, we instruct the LLM to: (i) generate samples that preserve the abstract syntactic structure (AST) of the original SQL queries, to mimic similar compositional structure of newly fired test queries to the original workload, and (ii)generate an equal number of compositionally-dissimilar samples that will enhance robustness by addressing a broad-range of in-domain schema-specific probes to tune our SLMs.

The pipeline consists of 3 stages and is designed to systematically construct high-quality synthetic samples- $(NL, CoT, SQL)$ tuples - while preserving schema validity, semantic correctness, and practical relevance. Prompts are provided in Table \ref{tab:synthetic_prompts_all}.

\textbf{Stage 1: Synthetic SQL Generation} For each SQL query in the workload as input,  we generate $k + k$ compositionally similar and dissimilar synthetic SQL queries, respectively. For this, we prompt the LLM with detailed context for the task and the workload SQL, along with the database schema and its corresponding table-column distribution over the workload. The distribution provides the table.column frequency for every corresponding table and column present in the DB schema over the entire workload set.(see Prompt 1, Table \ref{tab:synthetic_prompts_all}). 
These statistics serve as a weak prior over  frequent  schema (tables and columns) access patterns, guiding the LLM to generate SQL queries that reflect historical usage while still introducing structural diversity. 
We execute each synthetic SQL query and retain only those that run successfully, ensuring syntactic validity and schema consistency for downstream stages.

\textbf{Stage 2: Natural Language Questions (NLQs) Generation} For each synthetic SQL query, we generate a set of $n$ Natural Language (NL) questions by prompting the LLM to produce multiple paraphrases that preserve the query intent (Prompt 2, Table \ref{tab:synthetic_prompts_all}). This injects linguistic diversity into the synthetic samples, making the finetuned model robust to linguistic perturbations \cite{omnisql}, since enterprise users can phrase a same request in multiple different ways. Moreover, if the dataset provides for additional information: metadata like database schema descriptions, domain-knowledge, etc.; we utilise such information for workload samples to generate more natural phrases closer to the real-world questioner as opposed to DB specific entity relevant phrases. Table \ref{tab:hint_sql_nlq_example} provides examples which utilises the hint to disambiguate the schema entity in the SQL towards a user-friendly concept in the generated NL. 
\begin{table*}[t]
\centering
\small
\setlength{\tabcolsep}{5pt}
\renewcommand{\arraystretch}{1.2}
\begin{tabularx}{\textwidth}{@{} 
    c 
    >{\hsize=1.5\hsize\raggedright\arraybackslash}X 
    >{\hsize=0.6\hsize\raggedright\arraybackslash}X 
    >{\hsize=0.9\hsize\raggedright\arraybackslash}X 
    @{}}
\toprule
\textbf{\#} & \textbf{Synthetic SQL} & \textbf{Metadata \& Domain Knowledge} & \textbf{Synthetic NLQ} \\
\midrule
1 & SELECT T1.element, COUNT(T1.atom\_id) FROM atom AS T1 INNER JOIN molecule AS T2 ON T1.molecule\_id = T2.molecule\_id WHERE \colorbox{lightred}{T2.label = `+'} GROUP BY T1.element & \colorbox{lightred}{label = `+'} means \colorbox{lightgreen}{molecules are carcinogenic} & For each element, what is the total count of atoms belonging to \colorbox{lightgreen}{molecules that are classified as carcinogenic?} \\
\midrule
2 & SELECT COUNT(resultId) FROM results WHERE \colorbox{lightred}{time} IS NULL OR time = $''$ & \colorbox{lightred}{time} refers to \colorbox{lightgreen}{finish time}; & What is the total count of race entries where the \colorbox{lightgreen}{finish time} for a driver was unrecorded or empty? \\
\midrule
3 & SELECT T3.name FROM drivers AS T1 INNER JOIN lapTimes AS T2  ON T1.driverId = T2.driverId INNER JOIN races AS T3 ON T2.raceId = T3.raceId WHERE \colorbox{lightred}{T1.nationality = 'British'} ORDER BY  T2.milliseconds DESC LIMIT 1 & \colorbox{lightred}{British} refers to the \colorbox{lightgreen}{United Kindom} & Which race had the slowest lap time recorded by a driver from the \colorbox{lightgreen}{United Kingdom}? \\
\midrule
4 & SELECT CAST \colorbox{lightred}{(SUM(CASE WHEN Currency = 'CZK' THEN 1 ELSE 0 END} \colorbox{lightred}{AS REAL) * 100 / COUNT(CustomerID)} FROM customers WHERE  Segment = 'SME'; & \colorbox{lightgreen}{Percentage of KAM} uses Euro = \colorbox{lightred}{(Total of KAM uses Euro /} \colorbox{lightred}{Total of KAM) * 100\%} & What \colorbox{lightgreen}{percentage of customers} in the 'SME' segment use 'CZK' as their currency? \\
\bottomrule
\end{tabularx}
\caption{Using metadata and domain knowledge to produce a more natural NL Question from a SQL that uses a schematic reference.\colorbox{lightred}{Red} describes the schematic reference in SQL; \colorbox{lightgreen}{green} suggests disambiguation by its common real-world reference using \textit{hints} and subsequent use in generated NL.}
\label{tab:hint_sql_nlq_example}
\end{table*}

An extra LLM call (Prompt 3, Table~\ref{tab:synthetic_prompts_all}) then checks whether these $n$ semantically equivalent questions express a meaningful, practically useful information need in the target DB domain. This filters out synthetic NL--SQL pairs that are syntactically valid but unlikely in real workloads, as end-users would not pose them (Table~\ref{tab:practical_relevance_examples}).

\textbf{Stage 3: CoT Based SQL Refinement and Validation} If the set of $n$ questions passes Stage 2, then for each of those questions, we instruct an LLM  to generate a CoT-style reasoning trace and an SQL query that will answer that question based on the provided schema (Prompt 4, Table \ref{tab:synthetic_prompts_all}). 
This is motivated by prior studies \cite{omnisql} that SQL generated via CoT reasoning can diverge from the original synthetic SQL and often better align with the semantics of the questions by correcting minor issues such as unnecessary column selections, etc.  %
The SQL following the CoT is executed and its result is compared with that of synthetic SQL from which the $n$ questions are generated. If the execution results match, we retain the CoT-derived SQL and its corresponding question (to ensure semantic equivalence) as  the final synthetic samples $(NLQ,CoT,SQL)$.

\subsection{Dataset}
\begin{table}[]
\centering
\small
\setlength{\tabcolsep}{6pt}
\renewcommand{\arraystretch}{1.2}
\begin{tabularx}{\columnwidth}{@{}l l X@{}}
\toprule
\textbf{Type} & \textbf{Database} & \textbf{Generated NL from Synthetic SQL} \\
\midrule
\multirow{4}{*}{Irrelevant} & superhero & What are the names of superheroes who are male and whose full name starts with `S', or who weigh more than 100 kg? \\
 & card games & What is the sum of the unique ID numbers for all cards that have a gold border? \\
\midrule
\multirow{4}{*}{Relevant} & superhero & What are the names and heights of the 5 tallest superheroes? \\
 & card games & For each card rarity, how many cards have German foreign language data, ordered from the rarity with the most cards to the least? \\
\bottomrule
\end{tabularx}
\caption{Motivating examples for practical-relevance filtering of synthetic pairs. While \textit{Irrelevant} questions are still executable, only \textit{Relevant} ones reflect realistic needs.}
\label{tab:practical_relevance_examples}
\end{table}

To simulate a scarce enterprise workload setting, we impose four conditions over existing benchmark datasets for the selection of \emph{each database and its corresponding NL-SQL pairs}: 
(i)~\textbf{Schema and query complexity.}
Enterprise schema resolution requires domain knowledge, with queries involving deep nesting,
joins, and aggregates. Early benchmarks~\cite{Li2014ConstructingAI,athena,Iyer2017LearningAN}
and BULL~\cite{zhang2024finsqlmodelagnosticllmsbasedtexttosql} (${>}80\%$ accuracy even with older models) fall short. (ii)~\textbf{Distributional consistency.} Workload and test queries must follow similar distributions over schema elements and query compositions. SEDE~\cite{Hazoom2021TexttoSQLIT} and EHRSQL~\cite{Joy2024ProjectPA} present maximally diverse templates and are
excluded. (iii)~\textbf{Minimum size.} Each database must provide at least 100 NL-SQL pairs for a meaningful workload and test split for adaptation and evaluation, respectively. This rules out
Beaver~\cite{beaver}, Archer~\cite{zheng-etal-2024-archer}, and Spider
2.0~\cite{spider2}. (iv)~\textbf{SQLite syntax.} Our task-aware SLMs generate
only SQLite-based SQLs, excluding BiomedSQL~\cite{koretsky2026biomedsqltexttosqlscientificreasoning}
(BigQuery) and LogicCat~\cite{liu2025logiccatchainofthoughttexttosqlbenchmark} (MySQL).

This yields us with \textbf{BirdBench-dev}~\cite{BirdSQL} (11 DBs, total 1534 NL-SQL pairs) and
\textbf{Science Benchmark}~\cite{ScienceBenchmark} (3 DBs, 200 NL-SQL pairs each).
Bird train-split databases are excluded as they overlap with pretraining data of
the SLMs we fine-tune \& evaluate upon. For each dataset, we construct a 50:50 random workload-test split per database (${\approx}70$ pairs each for Bird; for Science Benchmark, we first merge the original
train and dev splits to correct an observed distributional drift before
splitting. Each workload split is augmented with 7--9 synthetic query pairs per
query (\S~\ref{subsubsec:sft-synth-method}). To ensure robustness of results to split
randomness, we create two independent split-sets per database, treating each
database--split combination as a distinct evaluation sample.

\subsection{Hyperparameter-tuning strategy for SFT}
\label{subsec:hyper_tuning_strategy}
Effective hyperparameter tuning is critical for fine-tuning in low-data regimes. We tune hyperparameters to optimize both SFT \& SFT with synthetic data. We utilize QLoRA framework\cite{qlora} with a rank r $\in$ \{32, 128\} for our SFT experiments, since (i) we operate under limited workload data setting for fine-tuning \cite{bohnet2025comparative}, \& (ii) it allows task-aware SLMs to prevent catastrophic forgetting \cite{xulora, nwaiwu2025parameter}. Additionally, a scarce workload does not allow us to carve out a validation set for hyperparameter optimisation and establish model convergence criteria via early stopping. Hence, we define a \emph{Retention Set} aimed to (i) control overfitting over the workload set \& generalizability over the test set, (ii) act as a proxy for the validation set in selecting the best checkpoint across rank \& epochs dimensions during finetuning. We curate this \emph{Retention set} by randomly sampling databases from the pre-training data of the SLM and subsequently randomly choosing subset of their corresponding NL-SQL pairs. We then use this retention set as a validation set, \& perform hyperparameter tuning of the SLM over the workload to obtain the best checkpoint. For this, we perform grid search over ranks \& use early stopping to obtain the optimal checkpoint.

\subsection{Metrics}
We use execution accuracy~\citep{evals} as our primary metric, comparing predicted \& gold SQL execution results. Inference latency serves as a secondary metric to assess practical deployment cost.

\subsection{Models}\label{sec:model}

\subsubsection{Proprietary LLMs}
We compare zero-shot performance of Gemini~\citep{gem25} and GPT-5 ~\citep{gpt5} on our workload queries. Gemini consistently outperforms GPT-5 across all DBs and is chosen as our primary proprietary LLM.

\subsubsection{SLMs}
We evaluate SLMs with strong coding ability, SQL exposure, \& NL-to-SQL pre-training: (i)~Qwen2.5-Coder-7B-Instruct~\citep{qwen25codertechnicalreport}, pre-trained on 70\% code data spanning 92 programming languages with text-code grounding, then instruction-tuned on high-quality synthetic data (code, math, reasoning, NL-to-SQL) \& refined via multi-stage reinforcement learning; \& (ii)~OmniSQL-7B~\citep{omnisql}, built atop Qwen2.5-Coder-7B-Instruct \& further fine-tuned on SynSQL-2.5M (2.5M samples, 16K databases) together with BirdBench~\citep{BirdSQL} \& Spider~\citep{spider} training sets. Zero-shot evaluation on our workload shows OmniSQL-7B outperforms Qwen2.5-Coder-7B-Instruct across all databases; we therefore adopt OmniSQL-7B for all future experiments \& for generating gold reasoning traces.

\subsection{Opted Out Learning Paradigms}
 We do not consider certain learning paradigms as options for workload adaptation. Preliminary observations and past research \cite{Wei2022EmergentAO, msc_sql} indicate that ICL using SLMs do not provide good results for unseen test queries. Our initial experiments presented in \S~\ref{sec:opt_ICL} also demonstrate similar results, where SLMs attempting to harness ICL perform very poorly even compared to its zero-shot baseline.

Recent  works \cite{Pourreza2025ReasoningSQLRL, Gajjar2025CogniSQLR1ZeroLR, Ma2025SQLR1TN, arcticText2SQLR1SR}  performed specialised RL (Reinforcement Learning)-tuning to learn implicitly from real execution correctness of SQLs as reward signals. However, our initial experiments demonstrate no superior gains of RL-tuning over SFT. Hence, we omit RL as one of the learning paradigms for our exploration (\S~\ref{sec:opt_RL}).

Finally, another possible strategy of hyperparameter tuning in case of scarce workload is to carve out validation set from the synthetically generated data. However, as for SFT training we use the retention set for hyperparameter tuning, we keep the same setting for SFT with synthetic data to ensure fair comparison.
\section{Results and Discussion}
\label{sec:rnd}
Table \ref{tab:results} presents results for each of the DBs on their test sets using both model classes: (LLM vs SLM) and different learning paradigms(few-shot ICL, vanilla SFT, or synthetic data-augmented SFT) under consideration. Vanilla SFT matches or exceeds few-shot ICL in 12 of 28 samples while delivering over 100$\times$ lower latency. Additionally, upon optionally considering generated synthetic data along with the workload, SFT matches or outperforms ICL in 17 out of 28 samples, establishing the efficacy of this approach.

The results further reveal that the optimal learning paradigm is split-dependent: only 3 of 14 databases—\emph{oncomx}, \emph{sdss}, and \emph{superhero}—retain the same paradigm across both splits. Since a model's internal domain knowledge for a given database is fixed across its two splits, these differing outcomes cannot arise from within-model knowledge shifts, and instead reflect distributional differences between the test splits in query-specific complexity. 

The \emph{sdss} DB is notable for its abysmally low absolute baseline performance on both models, yet the LLM baseline remains substantially stronger than the SLM's, so ICL with the LLM outperforms the SLM-based SFT paradigms. Manual inspection attributes this to a cross-model—not cross-split—effect: a pronounced mismatch between the domain of \emph{sdss} and the SLM's pre-training domains yields weaker internal knowledge, partially offset by the LLM's stronger generalization from its larger training corpus and parameter space.

\begin{table}[]
\centering
\caption{Execution accuracy across various model classes and learning paradigms. Gemini 2.5-flash as the LLM and OmniSQL-7b as the SLM. Test set results are in the base (zero-shot),  in-context learning (ICL) (few-shot), Supervised Fine Tuning (SFT) and fine-tuning (SFT) with augmenting generated synthetic (Syn) data settings. \#T: Number of Test queries; Gem: Gemini; Omni: OmniSQL; \underline{\textbf{bold and underline}}: best, and \textbf{bold}: second best performance on test set. Each database and one of the two split-sets is a distinct sample.}
\label{tab:results}
\resizebox{\columnwidth}{!}{%
\setlength{\tabcolsep}{4pt}
\begin{tabular}{@{}lrrrrrr@{}}
\toprule
\multicolumn{2}{@{}l}{\textbf{Method}}
  & \multicolumn{2}{c}{\textbf{Test: Base}}
  & \textbf{ICL}
  & \textbf{SFT}
  & \textbf{w/Syn} \\
\cmidrule(lr){3-4}
\textbf{Database} & \textbf{\#T}
  & \textbf{Gem} & \textbf{Omni}
  & \textbf{Gem}
  & \textbf{Omni}
  & \textbf{Omni} \\
\midrule
superhero$_1$        & 65  & 86.2          & 57.3          & 87.6             & \textbf{87.7} & \underline{\textbf{89.2}} \\
financial$_1$        & 53  & \textbf{67.9} & 58.5          & 64.2             & 62.3          & \underline{\textbf{69.8}} \\
toxicology$_1$       & 73  & \textbf{69.9} & 56.2          & 67.1             & 68.5          & \underline{\textbf{74.0}} \\
e.\ football 2$_1$   & 65  & \underline{\textbf{72.3}} & 66.2          & \textbf{69.2}             & \textbf{69.2}          & 60.0\\
card games$_1$       & 96  & 60.4          & 57.3          & 61.5             & \underline{\textbf{67.7}} & \textbf{63.5}          \\
cal.\ schools$_1$    & 45  & 53.3          & 57.8          & 53.3             & \underline{\textbf{71.1}} & \textbf{66.7}          \\
thrombosis$_1$       & 82  & \textbf{47.6}          & \underline{\textbf{51.2}} & 46.3             & \underline{\textbf{51.2}} & \underline{\textbf{51.2}}          \\
student club$_1$     & 79  & 75.9          & 78.5          & \textbf{81.0}    & \underline{\textbf{83.5}} & 79.8          \\
oncomx$_1$           & 94  & 62.7          & 61.7          & 67.0             & \underline{\textbf{73.4}} & \textbf{69.2}          \\
codebase co.$_1$     & 93  & 67.7          & 64.5          & \underline{\textbf{71.0}}    & \underline{\textbf{71.0}} & \textbf{68.8}          \\
cordis$_1$           & 95  & 52.6          & 60.0          & \underline{\textbf{67.4}}    & \textbf{66.3}          & \textbf{66.3}          \\
formula 1$_1$        & 87  & 59.8          & 51.7          & \underline{\textbf{64.4}}    & 57.5          & \textbf{60.9}          \\
debit card$_1$       & 32  & 62.5          & 62.5          & \underline{\textbf{75.0}}    & \textbf{71.9}          & 65.6          \\
sdss$_1$             & 100 & 44.0          & 34.0          & \underline{\textbf{66.0}}    & 39.0          & \textbf{56.0} \\
\midrule
\textbf{Avg.\ split 1} & & \textbf{62.2} & \textbf{57.7} & \textbf{66.9} & \textbf{66.1} & \textbf{66.7} \\
\midrule
superhero$_2$        & 65  & 87.7          & 86.2          & 80.0             & \textbf{90.8} & \underline{\textbf{92.3}} \\
financial$_2$        & 53  & 56.6          & 58.5          & \textbf{67.9}    & \underline{\textbf{75.5}} & 66.0          \\
toxicology$_2$       & 73  & \textbf{64.4} & 54.8          & 58.9             & \underline{\textbf{65.8}} & \underline{\textbf{65.8}}          \\
e.\ football 2$_2$   & 65  & \textbf{78.5} & 75.4          & \textbf{78.5}    & \underline{\textbf{80.0}} & 76.9          \\
card games$_2$       & 96  & 54.2          & \textbf{56.3} & \underline{\textbf{59.4}}    & 51.0          & \textbf{56.3} \\
cal.\ schools$_2$    & 45  & 53.3          & 57.8          & \textbf{62.2}    & \textbf{62.2} & \underline{\textbf{64.4}} \\
thrombosis$_2$       & 82  & 54.8          & \textbf{63.4} & 54.9             & \underline{\textbf{64.6}} & \textbf{63.4}          \\
student club$_2$     & 79  & 72.2          & \textbf{77.2}          & \underline{\textbf{82.3}}    & 76.0          & \textbf{77.2}          \\
oncomx$_2$           & 94  & 67.0          & 60.6          & \textbf{73.4}    & \underline{\textbf{74.5}} & 66.0          \\
codebase co.$_2$     & 93  & 66.6          & 64.5          & \underline{\textbf{69.9}}    & \textbf{67.7}          & 66.7          \\
cordis$_2$           & 95  & 60.6          & 64.2          & \textbf{67.0}    & \underline{\textbf{68.4}} & 66.3          \\
formula 1$_2$        & 87  & 49.4          & 47.1          & \textbf{51.7}    & 49.4          & \underline{\textbf{54.0}} \\
debit card$_2$       & 32  & \underline{\textbf{81.3}} & 68.8          & \textbf{78.1}    & 71.9          & 68.8          \\
sdss$_2$             & 100 & \textbf{41.0}          & 31.0          & \underline{\textbf{65.0}}    & \textbf{43.0}          & 35.0          \\
\midrule
\textbf{Avg.\ split 2} & & \textbf{61.9} & \textbf{60.5} & \textbf{67.0} & \textbf{65.7} & \textbf{64.2} \\
\midrule
\textbf{Mean$\pm$Std.} & & $62.1{\pm}0.2$ & $59.1{\pm}2.0$ & $\underline{\mathbf{67.0{\pm}0.1}}$ & $\mathbf{65.9{\pm}0.3}$ & $65.4{\pm}1.7$ \\
\bottomrule
\textbf{Avg. Latency} & &2.5s &1s &270s &1s &1s \\
\bottomrule
\end{tabular}%
}
\end{table}
\subsection{Results on Model Selection}\label{sec:model_sel}
\begin{table}[]
\centering
\caption{Selection of LLM and SLM with the workload set and evaluation on the test set. Base, ICL and SFT refer to the zero-shot, few-shot and fine-tuned model results. Test: Test Set, Gem: Gemini; \textbf{`Bold'} indicates superior results within the group of comparisons: Gemini Vs GPT, Qwen Vs Omni. Wt. Av. Acc.: Weighted average accuracy over corresponding no. of workload and test samples; s:Seconds}.
\label{tab:set1_results}
\scriptsize
\setlength{\tabcolsep}{1.5pt}
\begin{tabular}{l cc|cc | cc|cc | cc | cc}
\toprule
\multirow{2}{*}{\textbf{Databases}} & \multicolumn{4}{c}{\textbf{Workload Set}} & \multicolumn{4}{c}{\textbf{Test: Base}} & \multicolumn{2}{c}{\textbf{Test : ICL }} & \multicolumn{2}{c}{\textbf{Test : SFT}} \\
\cmidrule(lr){2-5} \cmidrule(lr){6-9} \cmidrule(lr){10-11} \cmidrule(lr){12-13}
& Gem & GPT5 & Qwen & Omni & Gem & GPT5 & Qwen & Omni & Gem & GPT5 & Qwen & Omni \\
\midrule
card games          & \textbf{51.6} & 50.5 & 52.6 & \textbf{58.9} & \textbf{60.4} & 58.3 & 51.0 & \textbf{57.3} & 61.5       & \textbf{63.5} & 60.4 & \textbf{67.7 }\\
e. football 2     & \textbf{67.2} & 61.0 & 64.1 & \textbf{68.8} & \textbf{72.3} & 67.7 & 53.9 & \textbf{66.2} & 69.2       & \textbf{70.8} & 64.6 & \textbf{69.2} \\
superhero           & \textbf{90.6} & 78.1 & 92.2 & \textbf{92.2} & \textbf{86.2} & 75.4 & \textbf{81.5} & 57.3 & \textbf{87.6}       & 81.5 & 84.6 & \textbf{87.7} \\
student club        & \textbf{77.2} & 62.1 & 69.6 & \textbf{81.0} & \textbf{75.9} & 65.8 & 64.6 & \textbf{78.5} & \textbf{81.0}       & 77.2 & 76.0 & \textbf{83.5} \\
thrombosis   & \textbf{60.5} & 42.0 & 46.9 & \textbf{65.4} & \textbf{47.6} & 41.5 & 43.9 & \textbf{51.2} & \textbf{46.3}       & \textbf{46.3} & 54.9 & \textbf{51.2} \\
cordis              & \textbf{64.9} & 62.8 & 55.3 & \textbf{66.0} & \textbf{52.6} & 50.5 & 47.4 & \textbf{60.0} & \textbf{67.4} & 36.6 & \textbf{67.4} & 66.3 \\
cal. schools      & \textbf{47.7} & 29.5 & 25.0 & \textbf{52.3} & \textbf{53.3} & 44.4 & 37.8 & \textbf{57.8} & 53.3       & \textbf{62.2} & 53.3 & \textbf{71.1} \\
codebase co.      & \textbf{68.8} & 61.3 & 59.1 & \textbf{66.7} & \textbf{67.7} & 66.6 & 45.2 & \textbf{64.5} & \textbf{71.0}       & \textbf{71.0} & 65.6 & \textbf{71.0} \\
oncomx              & \textbf{70.2} & 68.1 & 60.6 & \textbf{66.0} & \textbf{62.7} & 58.5 & 52.1 & \textbf{61.7} & 67.0       & \textbf{70.2} & 62.8 & \textbf{73.4} \\
financial           & 56.6 & \textbf{58.5} & 26.4 & \textbf{52.8} & \textbf{67.9} & 56.6 & 47.2 &\textbf{ 58.5 }& \textbf{64.2}       & 62.3 & 60.4 & \textbf{62.3} \\
toxicology          & \textbf{61.1} & 56.9 & 44.4 & \textbf{55.6} & \textbf{69.9} & 60.3 & 39.7 & \textbf{56.2} & \textbf{67.1}       & 65.8 & 61.6 & \textbf{68.5} \\
debit card   & \textbf{75.0} & 50.0 & 40.6 & \textbf{65.6} & \textbf{62.5} & 56.3 & 46.9 & \textbf{62.5} & \textbf{75.0}       & 62.5 & 53.1 & \textbf{71.9} \\
sdss                & \textbf{44.0} & 29.0 & 30.0 & \textbf{36.0} & \textbf{44.0} & 29.0 & 28.0 & \textbf{34.0} & 66.0       & \textbf{68.0} & 46.0 & \textbf{39} \\
formula 1           & \textbf{52.9} & 33.3 & 40.2 & \textbf{49.4} & \textbf{59.8} & 42.5 & 39.1 & \textbf{51.7} & \textbf{64.4}       & 57.5 & 51.7 & \textbf{57.5} \\
\midrule
\textbf{Wt. Av. Acc.}  & \textbf{62.7} & 53.2 & 51.5 & \textbf{62.1} & \textbf{62.2} & 54.6 & 48.0 & \textbf{57.7 }&  \textbf{66.9}        & 63.5    & 61.7 & \textbf{66.1} \\
\textbf{Av. Latency}& 2.5s &     & 1s    & 1s   & 1s & 2.5s   &  1s   & 1s    & 270s         &     & 1s    & 1s \\
\bottomrule
\end{tabular}
\end{table}

\subsubsection{Proprietary LLMs}\label{sec:model_sel_llm}
We choose Gemini as our primary proprietary LLM over GPT-5 as it consistently outperformed across all the DBs using their workload. To validate our model selection, we evaluate both models on the test set in zero-shot and few-shot ICL settings. For few-shot ICL, we treat the workload as a repository of NL--SQL pairs and retrieve exemplars with the multilingual-e5-large-instruct embedding model~\cite{wang-etal-2024-improving-text} to generate SQL for unseen test queries (\S~\ref{subsubsec:icl-method}). Gemini surpasses GPT-5 on 12 of 14 DBs with zero-shot and on 10 of 14 with few-shot ICL, supporting our selection
(Table \ref{tab:set1_results}).

\begin{table}[]
    \centering
    \caption{Test set execution accuracy (\%) of LLM (Gemini) and SLM (OmniSQL) for ICL.}
    \label{tab:icl_slm}
    \small
    \setlength{\tabcolsep}{2pt}
    \begin{tabular}{lccc}
        \toprule
        \textbf{Database} & \textbf{ICL: LLM} & \textbf{Base: SLM} & \textbf{ICL: SLM} \\
        \midrule
        
        toxicology & 64.4 & 56.2 & 46.6 \\
        card games & 55.2 & 57.3 & 27.1 \\
        superhero & 73.9 & 57.3 & 47.7 \\
        e. football 2 & 66.1 & 66.2 & 30.8 \\
        debit card & 67.4 & 62.5 & 0 \\
        \bottomrule
    \end{tabular}
\end{table} 

\subsubsection{SLMs}\label{sec:model_sel_slm}

We select OmniSQL-7B as our SLM, as it outperforms Qwen2.5-Coder-7B-Instruct in zero-shot evaluation on the workload across all DBs (Table~\ref{tab:set1_results}). To validate this choice, we also compare both models in the zero-shot and SFT settings, with SFT on the SQL workload. OmniSQL-7B consistently outperforms Qwen2.5-Coder-7B-Instruct on 13 of 14 DBs in both. We attribute this performance gap to OmniSQL's specialized training: although Qwen2.5-Coder-7B-Instruct includes general NL-to-SQL fine-tuning, OmniSQL is an extended checkpoint explicitly fine-tuned on a massive synthetic dataset of 2.5M NL-to-SQL samples curated from real-world DBs. 

\subsection{Insights on Opted Out Learning Paradigms}\label{sec:opt}
This section analyzes and justifies the exclusion of the opted out learning paradigms from our proposed approaches.
\subsubsection{ICL with SLMs}\label{sec:opt_ICL}
Table \ref{tab:icl_slm} highlights the performance comparison of LLM (Gemini 2.5-flash) and SLM (OmniSQL-7B) to perform In-Context Learning (ICL). We compare the results across 5 databases, utilizing their workload set to provide relevant top-k few-shots using substring-based retrieval and infer on the test set. The results demonstrate significant degradation of SLM performance even from the baseline, highlighting that task-specific finetuned SLM  is not robust for ICL. This might be the result of the way the SLMs have been  instruction tuned, without taking into consideration the possibility of inference time ICL (Instruction tuning samples do not take into consideration few-shots for the ground-truth SQL predictions for the given natural language query). 
Consequently, we omit this as a possible learning paradigm. 

\begin{table}[!h]
\centering
\small
\caption{Test set execution accuracy (\%) with Arctic-Text2SQL-R1: Base, GRPO, GRPO with Gold Completion, and SFT. Results correspond to checkpoints after 10 training epochs for GRPO-based methods and 2 epochs for SFT.}
\label{tab:rl_slm}
\begin{tabular}{lcccc}
\toprule
\textbf{Database} & 
\textbf{Base} & 
\textbf{GRPO} & 
\textbf{GRPO w/ Gold} &
\textbf{SFT} \\
\midrule
calif. schools      & 71.1 & 68.9 & 77.8 & 66.7 \\
financial           & 62.3 & 66.0 & 67.9 & 66.0 \\
toxicology          & 58.9 & 53.4 & 58.9 & 65.8 \\
card games          & 63.5 & 65.6 & 64.6 & 62.5 \\
codebase comm.      & 65.6 & 62.4 & 66.7 & 68.8 \\
superhero           & 89.2 & 87.7 & 87.7 & 86.2 \\
formula 1           & 56.3 & 56.3 & 54.0 & 60.9 \\
eur. football 2     & 67.7 & 69.2 & 67.7 & 67.7 \\
thrombosis pred.    & 65.9 & 64.6 & 65.9 & 59.8 \\
student club        & 86.1 & 84.8 & 86.1 & 81.0 \\
debit card spec.    & 59.4 & 59.4 & 59.4 & 68.8 \\
\midrule
\textbf{Wt. Avg. Accuracy} & \textbf{68.1} & \textbf{67.0} & \textbf{68.4} & \textbf{68.2} \\
\textbf{Avg. Train Time} & \textbf{-} & \textbf{$\approx14 h$} & \textbf{$\approx14 h$} & \textbf{$\approx150s$} \\
\bottomrule
\end{tabular}
\end{table}

\begin{table}[]
    \centering
    \caption{Test set execution accuracy (\%) between ICL-Base and ICL-Substring retrieval strategies with Gemini.}    \label{tab:icl_retrieval_comparison}
    \small
    \setlength{\tabcolsep}{2pt}
    \begin{tabular}{lcc}
        \toprule
        \textbf{Database} & \textbf{ICL-Base} & \textbf{ICL-Substring} \\
         & \textbf{Retrieval (\%)} & \textbf{Retrieval (\%)} \\
        \midrule
        cal. schools & \textbf{53.3} & 53.3 \\
        financial & 49.1 & \textbf{54.7} \\
        toxicology & 56.2 & \textbf{64.4} \\
        card games & 51.0 & \textbf{55.2} \\
        codebase co. & \textbf{67.7} & 67.7 \\
        superhero & \textbf{76.9} & 73.9 \\
        formula 1 & 49.5 & \textbf{52.9} \\
        e. football 2 & 56.9 & \textbf{66.1} \\
        thrombosis & 35.4 & \textbf{43.9} \\
        student club & 69.6 & \textbf{76.0} \\
        debit card & \textbf{65.6} & 59.4 \\
        cordis & 54.7 & \textbf{65.3} \\
        oncomx & 63.8 & \textbf{67.0} \\
        sdss & 52.0 & \textbf{66.0} \\
        \midrule
        \textbf{Wt. Avg. Accuracy} & 56.8 & \textbf{62.2} \\
        \textbf{Avg. Latency} & 15 sec & 270 sec \\ 
        \bottomrule
    \end{tabular}
\end{table}

\subsubsection{Reinforcement Learning}\label{sec:opt_RL}
We compare Arctic-Text2SQL-R1-7B under four settings: zero-shot (Base), GRPO-based RL tuning~\cite{grpo}, GRPO with Gold Completion, and SFT with the labeled workload, with execution accuracy performance over the test set (Table~\ref{tab:rl_slm}). We choose Arctic-Text2SQL-R1-7B for this experiment as its already RL-trained over larger labelled NL-to-SQL datasets \cite{arcticText2SQLR1SR}.

GRPO~\cite{grpo} is a group-based RL algorithm in which the model generates a group of candidate completions for a given prompt, and a reward function assigns scores to each completion. These per-group completions enable the computation of relative advantages, thereby stabilizing training and encouraging more robust policy updates. In our setting, for each NLQ over schema $D$, the SLM generates a group of candidate SQL queries. In our experiments, these candidates are scored using the same reward function employed in training Arctic-Text2SQL-R1~\cite{arcticText2SQLR1SR}, and the model is updated based on their relative rewards. To further guide exploration, we experiment with GRPO with Gold Completion, where, for each NLQ, the gold SQL query is injected as one of the candidate completions in the group prior to loss computation. This guarantees at least one completion in the group receives the maximum possible reward, and thus we hypothesize that this would provide an explicit optimal reference during policy updates.

The empirical results indicate that standard GRPO-based RL tuning does not outperform vanilla SFT on the workload. While GRPO with Gold Completion improves over standard GRPO and performs comparably to SFT, it does not yield any statistically meaningful gains beyond supervised fine-tuning. Importantly, both RL-based approaches incur a substantial computational overhead, increasing training time by $\approx 168\times$ compared to SFT. These findings suggest that, in the workload-adaptive setting, supervised fine-tuning offers a more efficient and equally effective optimization strategy than RL-based alternatives. With this background, we omitted RL as one of the learning paradigms for our exploration.
 
\subsection{Workload Data needs for ICL and SFT}
To understand the minimum amount of labeled workload data required for SFT to become competitive with ICL, we analyze the execution accuracy trends on 5 test set DBs. 
We compare SFT using the task-aware SLM against ICL using LLM across randomly selected decreasing fractions of available workload queries (100\% to 0\%). Across all DBs, ICL exhibits relatively stable performance regardless of workload size%
. In contrast, SFT performance is strongly dependent on the amount of labeled workload data available. With very small fractions of workload (e.g., 0\% to 20\%), SFT often underperforms ICL and in some cases shows instability due to insufficient domain signal. However, as the workload fraction increases, SFT accuracy improves consistently. 
The SFT surpassing ICL crossover threshold occurs around 60\% of the labeled workload. In our setting, this corresponds on an average $\approx44$ workload queries.

\subsection{Comparison of Retrieval Methods for ICL} \label{sec:icl_retrieval_comparison}

Substring-based retrieval beats global query-based retrieval for ICL on 10 of 14 DBs and ties on 2, albeit at higher latency (Table~\ref{tab:icl_retrieval_comparison}). Hence we use it to retrieve few-shot examples for LLM-based ICL.
\section{Conclusion}
In this work, we address a highly practical yet under-explored enterprise challenge of utilizing scarce, historic SQL workloads to enhance NL-to-SQL systems. Given an enterprise database and a small amount of labeled workload, we propose an alternative workload-adaptation strategy to fine-tune open-source \& task-aware SLMs over few-shot in-context learning with proprietary LLMs considering execution accuracy and latency. This approach equips enterprises with a robust blueprint for deploying highly efficient NL-to-SQL systems in production.

\section{Limitations}
We identify three primary limitations in our proposed work. (1) Expanding to more databases: The current workload strategy has been developed by experimenting with 14 DBs, which can be increased further including more DB workloads to make it robust. (2) Modifications to synthetic data generation pipeline: The current approach for synthetic data only tunes for query compositional coverage parameter, while keeping a static schematic compositional structure and a check for practical-relevance filtering - these are simpler, prompt-based approaches and without strict guarantees of the final distribution suitable to represent workload scenarios, and real-world query complexity. (3) Hyperparameter-tuning: Can be extended to much wider parameter space along with a better retention set; or even other methods to choose the best checkpoints.

\bibliographystyle{ACM-Reference-Format}
\bibliography{custom}


\begin{thebibliography}{45}


\ifx \showCODEN    \undefined \def \showCODEN     #1{\unskip}     \fi
\ifx \showISBNx    \undefined \def \showISBNx     #1{\unskip}     \fi
\ifx \showISBNxiii \undefined \def \showISBNxiii  #1{\unskip}     \fi
\ifx \showISSN     \undefined \def \showISSN      #1{\unskip}     \fi
\ifx \showLCCN     \undefined \def \showLCCN      #1{\unskip}     \fi
\ifx \shownote     \undefined \def \shownote      #1{#1}          \fi
\ifx \showarticletitle \undefined \def \showarticletitle #1{#1}   \fi
\ifx \showURL      \undefined \def \showURL       {\relax}        \fi
\providecommand\bibfield[2]{#2}
\providecommand\bibinfo[2]{#2}
\providecommand\natexlab[1]{#1}
\providecommand\showeprint[2][]{arXiv:#2}

\bibitem[Baik et~al\mbox{.}(2019)]%
        {BridgesemanticgapQueryLogs}
\bibfield{author}{\bibinfo{person}{Christopher Baik}, \bibinfo{person}{H.~V.
  Jagadish}, {and} \bibinfo{person}{Yunyao Li}.}
  \bibinfo{year}{2019}\natexlab{}.
\newblock \showarticletitle{Bridging the Semantic Gap with SQL Query Logs in
  Natural Language Interfaces to Databases}. In \bibinfo{booktitle}{\emph{2019
  IEEE 35th International Conference on Data Engineering (ICDE)}}.
  \bibinfo{publisher}{IEEE}, \bibinfo{pages}{374–385}.
\newblock
\href{https://doi.org/10.1109/icde.2019.00041}{doi:\nolinkurl{10.1109/icde.2019.00041}}


\bibitem[Bohnet et~al\mbox{.}(2025)]%
        {bohnet2025comparative}
\bibfield{author}{\bibinfo{person}{Bernd Bohnet}, \bibinfo{person}{Rumen
  Dangovski}, \bibinfo{person}{Kevin Swersky}, \bibinfo{person}{Sherry Moore},
  \bibinfo{person}{Arslan Chaudhry}, \bibinfo{person}{Kathleen Kenealy}, {and}
  \bibinfo{person}{Noah Fiedel}.} \bibinfo{year}{2025}\natexlab{}.
\newblock \showarticletitle{A Comparative Analysis of LLM Adaptation: SFT,
  LoRA, and ICL in Data-Scarce Scenarios}.
\newblock \bibinfo{journal}{\emph{arXiv preprint arXiv:2511.00130}}
  (\bibinfo{year}{2025}).
\newblock


\bibitem[Bubeck et~al\mbox{.}(2025)]%
        {gpt5}
\bibfield{author}{\bibinfo{person}{S{\'e}bastien Bubeck} {et~al\mbox{.}}}
  \bibinfo{year}{2025}\natexlab{}.
\newblock \showarticletitle{Early science acceleration experiments with GPT-5}.
\newblock \bibinfo{journal}{\emph{arXiv preprint arXiv:2511.16072}}
  (\bibinfo{year}{2025}).
\newblock
\urldef\tempurl%
\url{https://arxiv.org/abs/2511.16072}
\showURL{%
\tempurl}


\bibitem[Chang et~al\mbox{.}(2023)]%
        {drspider}
\bibfield{author}{\bibinfo{person}{Shuaichen Chang}, \bibinfo{person}{Jun
  Wang}, \bibinfo{person}{Mingwen Dong}, \bibinfo{person}{Lin Pan},
  \bibinfo{person}{Henghui Zhu}, \bibinfo{person}{Alexander~Hanbo Li},
  \bibinfo{person}{Wuwei Lan}, \bibinfo{person}{Sheng Zhang},
  \bibinfo{person}{Jiarong Jiang}, \bibinfo{person}{Joseph Lilien},
  \bibinfo{person}{Steve Ash}, \bibinfo{person}{William~Yang Wang},
  \bibinfo{person}{Zhiguo Wang}, \bibinfo{person}{Vittorio Castelli},
  \bibinfo{person}{Patrick Ng}, {and} \bibinfo{person}{Bing Xiang}.}
  \bibinfo{year}{2023}\natexlab{}.
\newblock \bibinfo{title}{Dr.Spider: A Diagnostic Evaluation Benchmark towards
  Text-to-SQL Robustness}.
\newblock
\showeprint[arxiv]{2301.08881}~[cs.CL]
\urldef\tempurl%
\url{https://arxiv.org/abs/2301.08881}
\showURL{%
\tempurl}


\bibitem[Chen et~al\mbox{.}(2025)]%
        {beaver}
\bibfield{author}{\bibinfo{person}{Peter~Baile Chen}, \bibinfo{person}{Fabian
  Wenz}, \bibinfo{person}{Yi Zhang}, \bibinfo{person}{Devin Yang},
  \bibinfo{person}{Justin Choi}, \bibinfo{person}{Nesime Tatbul},
  \bibinfo{person}{Michael Cafarella}, \bibinfo{person}{Çağatay Demiralp},
  {and} \bibinfo{person}{Michael Stonebraker}.}
  \bibinfo{year}{2025}\natexlab{}.
\newblock \bibinfo{title}{BEAVER: An Enterprise Benchmark for Text-to-SQL}.
\newblock
\showeprint[arxiv]{2409.02038}~[cs.CL]
\urldef\tempurl%
\url{https://arxiv.org/abs/2409.02038}
\showURL{%
\tempurl}


\bibitem[Cook et~al\mbox{.}(2025)]%
        {cook2025continuallearningdomainknowledge}
\bibfield{author}{\bibinfo{person}{Thomas Cook}, \bibinfo{person}{Kelly Patel},
  \bibinfo{person}{Sivapriya Vellaichamy}, \bibinfo{person}{Udari~Madhushani
  Sehwag}, \bibinfo{person}{Saba Rahimi}, \bibinfo{person}{Zhen Zeng}, {and}
  \bibinfo{person}{Sumitra Ganesh}.} \bibinfo{year}{2025}\natexlab{}.
\newblock \bibinfo{title}{Continual Learning of Domain Knowledge from Human
  Feedback in Text-to-SQL}.
\newblock
\showeprint[arxiv]{2511.10674}~[cs.CL]
\urldef\tempurl%
\url{https://arxiv.org/abs/2511.10674}
\showURL{%
\tempurl}


\bibitem[Dettmers et~al\mbox{.}(2023)]%
        {qlora}
\bibfield{author}{\bibinfo{person}{Tim Dettmers}, \bibinfo{person}{Artidoro
  Pagnoni}, \bibinfo{person}{Ari Holtzman}, {and} \bibinfo{person}{Luke
  Zettlemoyer}.} \bibinfo{year}{2023}\natexlab{}.
\newblock \showarticletitle{QLORA: efficient finetuning of quantized LLMs}. In
  \bibinfo{booktitle}{\emph{Proceedings of the 37th International Conference on
  Neural Information Processing Systems}} (New Orleans, LA, USA)
  \emph{(\bibinfo{series}{NIPS '23})}. \bibinfo{publisher}{Curran Associates
  Inc.}, \bibinfo{address}{Red Hook, NY, USA}, Article
  \bibinfo{articleno}{441}, \bibinfo{numpages}{28}~pages.
\newblock


\bibitem[Gajjar et~al\mbox{.}(2025)]%
        {Gajjar2025CogniSQLR1ZeroLR}
\bibfield{author}{\bibinfo{person}{Kushal Gajjar}, \bibinfo{person}{Harshit~S.
  Sikchi}, \bibinfo{person}{Arpit~Singh Gautam}, \bibinfo{person}{Marc
  Hammons}, {and} \bibinfo{person}{Saurabh Jha}.}
  \bibinfo{year}{2025}\natexlab{}.
\newblock \showarticletitle{CogniSQL-R1-Zero: Lightweight Reinforced Reasoning
  for Efficient SQL Generation}.
\newblock \bibinfo{journal}{\emph{ArXiv}}  \bibinfo{volume}{abs/2507.06013}
  (\bibinfo{year}{2025}).
\newblock
\urldef\tempurl%
\url{https://api.semanticscholar.org/CorpusID:280112837}
\showURL{%
\tempurl}


\bibitem[Hazoom et~al\mbox{.}(2021)]%
        {Hazoom2021TexttoSQLIT}
\bibfield{author}{\bibinfo{person}{Moshe Hazoom}, \bibinfo{person}{Vibhor
  Malik}, {and} \bibinfo{person}{Ben Bogin}.} \bibinfo{year}{2021}\natexlab{}.
\newblock \showarticletitle{Text-to-SQL in the Wild: A Naturally-Occurring
  Dataset Based on Stack Exchange Data}.
\newblock \bibinfo{journal}{\emph{ArXiv}}  \bibinfo{volume}{abs/2106.05006}
  (\bibinfo{year}{2021}).
\newblock
\urldef\tempurl%
\url{https://api.semanticscholar.org/CorpusID:235377010}
\showURL{%
\tempurl}


\bibitem[Hernandez et~al\mbox{.}(2021)]%
        {hernandez2021scaling}
\bibfield{author}{\bibinfo{person}{Danny Hernandez}, \bibinfo{person}{Jared
  Kaplan}, \bibinfo{person}{Tom Henighan}, {and} \bibinfo{person}{Sam
  McCandlish}.} \bibinfo{year}{2021}\natexlab{}.
\newblock \showarticletitle{Scaling laws for transfer}.
\newblock \bibinfo{journal}{\emph{arXiv preprint arXiv:2102.01293}}
  (\bibinfo{year}{2021}).
\newblock


\bibitem[Hosseinzadeh et~al\mbox{.}(2025)]%
        {msc_sql}
\bibfield{author}{\bibinfo{person}{Rasa Hosseinzadeh},
  \bibinfo{person}{Guangwei Yu}, \bibinfo{person}{Jesse~C. Cresswell},
  \bibinfo{person}{Zhaoyan Liu}, \bibinfo{person}{Satya~Krishna Gorti},
  \bibinfo{person}{Noël Vouitsis}, \bibinfo{person}{Ilan Gofman}, {and}
  \bibinfo{person}{Jiapeng Wu}.} \bibinfo{year}{2025}\natexlab{}.
\newblock \bibinfo{title}{MSc-SQL: Multi-Sample Critiquing Small Language
  Models For Text-To-SQL Translation}.
\newblock
\showeprint[arxiv]{2410.12916}~[cs.CL]
\urldef\tempurl%
\url{https://arxiv.org/abs/2410.12916}
\showURL{%
\tempurl}


\bibitem[Hui et~al\mbox{.}(2024)]%
        {qwen25codertechnicalreport}
\bibfield{author}{\bibinfo{person}{Binyuan Hui}, \bibinfo{person}{Jian Yang},
  \bibinfo{person}{Zeyu Cui}, \bibinfo{person}{Jiaxi Yang},
  \bibinfo{person}{Dayiheng Liu}, \bibinfo{person}{Lei Zhang},
  \bibinfo{person}{Tianyu Liu}, \bibinfo{person}{Jiajun Zhang},
  \bibinfo{person}{Bowen Yu}, \bibinfo{person}{Keming Lu}, \bibinfo{person}{Kai
  Dang}, \bibinfo{person}{Yang Fan}, \bibinfo{person}{Yichang Zhang},
  \bibinfo{person}{An Yang}, \bibinfo{person}{Rui Men}, \bibinfo{person}{Fei
  Huang}, \bibinfo{person}{Bo Zheng}, \bibinfo{person}{Yibo Miao},
  \bibinfo{person}{Shanghaoran Quan}, \bibinfo{person}{Yunlong Feng},
  \bibinfo{person}{Xingzhang Ren}, \bibinfo{person}{Xuancheng Ren},
  \bibinfo{person}{Jingren Zhou}, {and} \bibinfo{person}{Junyang Lin}.}
  \bibinfo{year}{2024}\natexlab{}.
\newblock \bibinfo{title}{Qwen2.5-Coder Technical Report}.
\newblock
\showeprint[arxiv]{2409.12186}~[cs.CL]
\urldef\tempurl%
\url{https://arxiv.org/abs/2409.12186}
\showURL{%
\tempurl}


\bibitem[Isik et~al\mbox{.}(2025)]%
        {DBLP:conf/iclr/Isik00PVK25}
\bibfield{author}{\bibinfo{person}{Berivan Isik}, \bibinfo{person}{Natalia
  Ponomareva}, \bibinfo{person}{Hussein Hazimeh}, \bibinfo{person}{Dimitris
  Paparas}, \bibinfo{person}{Sergei Vassilvitskii}, {and}
  \bibinfo{person}{Sanmi Koyejo}.} \bibinfo{year}{2025}\natexlab{}.
\newblock \showarticletitle{Scaling Laws for Downstream Task Performance in
  Machine Translation}. In \bibinfo{booktitle}{\emph{The Thirteenth
  International Conference on Learning Representations, {ICLR} 2025, Singapore,
  April 24-28, 2025}}. \bibinfo{publisher}{OpenReview.net}.
\newblock
\urldef\tempurl%
\url{https://openreview.net/forum?id=vPOMTkmSiu}
\showURL{%
\tempurl}


\bibitem[Iyer et~al\mbox{.}(2017)]%
        {Iyer2017LearningAN}
\bibfield{author}{\bibinfo{person}{Srini Iyer}, \bibinfo{person}{Ioannis
  Konstas}, \bibinfo{person}{Alvin Cheung}, \bibinfo{person}{Jayant
  Krishnamurthy}, {and} \bibinfo{person}{Luke Zettlemoyer}.}
  \bibinfo{year}{2017}\natexlab{}.
\newblock \showarticletitle{Learning a Neural Semantic Parser from User
  Feedback}. In \bibinfo{booktitle}{\emph{Annual Meeting of the Association for
  Computational Linguistics}}.
\newblock
\urldef\tempurl%
\url{https://api.semanticscholar.org/CorpusID:497108}
\showURL{%
\tempurl}


\bibitem[Jang and Li(2025)]%
        {RAGnl2sqlQueryCapsules}
\bibfield{author}{\bibinfo{person}{Jisoo Jang} {and} \bibinfo{person}{Wen-Syan
  Li}.} \bibinfo{year}{2025}\natexlab{}.
\newblock \showarticletitle{Retrieval-Augmented NL2SQL Generation with
  Data-Centric Query Capsules for Enterprise Applications}. In
  \bibinfo{booktitle}{\emph{Proceedings of the 2025 Annual International ACM
  SIGIR Conference on Research and Development in Information Retrieval in the
  Asia Pacific Region}} (China) \emph{(\bibinfo{series}{SIGIR-AP 2025})}.
  \bibinfo{publisher}{Association for Computing Machinery},
  \bibinfo{address}{New York, NY, USA}, \bibinfo{pages}{123–132}.
\newblock
\showISBNx{9798400722189}
\href{https://doi.org/10.1145/3767695.3769489}{doi:\nolinkurl{10.1145/3767695.3769489}}


\bibitem[Joy et~al\mbox{.}(2024)]%
        {Joy2024ProjectPA}
\bibfield{author}{\bibinfo{person}{Sourav Joy}, \bibinfo{person}{Rohan Ahmed},
  \bibinfo{person}{Argha Saha}, \bibinfo{person}{Minhaj Habil},
  \bibinfo{person}{Utsho Das}, {and} \bibinfo{person}{Partha Bhowmik}.}
  \bibinfo{year}{2024}\natexlab{}.
\newblock \showarticletitle{Project PRIMUS at EHRSQL 2024 : Text-to-SQL
  Generation using Large Language Model for EHR Analysis}. In
  \bibinfo{booktitle}{\emph{Clinical Natural Language Processing Workshop}}.
\newblock
\urldef\tempurl%
\url{https://api.semanticscholar.org/CorpusID:270766455}
\showURL{%
\tempurl}


\bibitem[Koretsky et~al\mbox{.}(2026)]%
        {koretsky2026biomedsqltexttosqlscientificreasoning}
\bibfield{author}{\bibinfo{person}{Mathew~J. Koretsky}, \bibinfo{person}{Maya
  Willey}, \bibinfo{person}{Owen Bianchi}, \bibinfo{person}{Chelsea~X.
  Alvarado}, \bibinfo{person}{Tanay Nayak}, \bibinfo{person}{Nicole Kuznetsov},
  \bibinfo{person}{Sungwon Kim}, \bibinfo{person}{Mike~A. Nalls},
  \bibinfo{person}{Daniel Khashabi}, {and} \bibinfo{person}{Faraz Faghri}.}
  \bibinfo{year}{2026}\natexlab{}.
\newblock \bibinfo{title}{BiomedSQL: Text-to-SQL for Scientific Reasoning on
  Biomedical Knowledge Bases}.
\newblock
\showeprint[arxiv]{2505.20321}~[cs.CL]
\urldef\tempurl%
\url{https://arxiv.org/abs/2505.20321}
\showURL{%
\tempurl}


\bibitem[Lei et~al\mbox{.}(2024)]%
        {spider2}
\bibfield{author}{\bibinfo{person}{Fangyu Lei}, \bibinfo{person}{Jixuan Chen},
  \bibinfo{person}{Yuxiao Ye}, \bibinfo{person}{Ruisheng Cao},
  \bibinfo{person}{Dongchan Shin}, \bibinfo{person}{Hongjin Su},
  \bibinfo{person}{Zhaoqing Suo}, \bibinfo{person}{Hongcheng Gao},
  \bibinfo{person}{Wenjing Hu}, \bibinfo{person}{Pengcheng Yin},
  \bibinfo{person}{Victor Zhong}, \bibinfo{person}{Caiming Xiong},
  \bibinfo{person}{Ruoxi Sun}, \bibinfo{person}{Qian Liu},
  \bibinfo{person}{Sida Wang}, {and} \bibinfo{person}{Tao Yu}.}
  \bibinfo{year}{2024}\natexlab{}.
\newblock \bibinfo{title}{Spider 2.0: Evaluating Language Models on Real-World
  Enterprise Text-to-SQL Workflows}.
\newblock
\showeprint[arxiv]{2411.07763}~[cs.CL]
\urldef\tempurl%
\url{https://arxiv.org/abs/2411.07763}
\showURL{%
\tempurl}


\bibitem[Li and Jagadish(2014)]%
        {Li2014ConstructingAI}
\bibfield{author}{\bibinfo{person}{Fei Li} {and} \bibinfo{person}{H.~V.
  Jagadish}.} \bibinfo{year}{2014}\natexlab{}.
\newblock \showarticletitle{Constructing an Interactive Natural Language
  Interface for Relational Databases}.
\newblock \bibinfo{journal}{\emph{Proc. VLDB Endow.}}  \bibinfo{volume}{8}
  (\bibinfo{year}{2014}), \bibinfo{pages}{73--84}.
\newblock
\urldef\tempurl%
\url{https://api.semanticscholar.org/CorpusID:12225249}
\showURL{%
\tempurl}


\bibitem[Li et~al\mbox{.}(2025)]%
        {omnisql}
\bibfield{author}{\bibinfo{person}{Haoyang Li}, \bibinfo{person}{Tieying
  Zhang}, \bibinfo{person}{Jing Zhang}, {et~al\mbox{.}}}
  \bibinfo{year}{2025}\natexlab{}.
\newblock \showarticletitle{OmniSQL: Synthesizing High-quality Text-to-SQL Data
  at Scale}.
\newblock \bibinfo{journal}{\emph{Proceedings of the VLDB Endowment}}
  \bibinfo{volume}{18}, \bibinfo{number}{11} (\bibinfo{year}{2025}).
\newblock
\href{https://doi.org/10.14778/3749646.3749723}{doi:\nolinkurl{10.14778/3749646.3749723}}


\bibitem[Li et~al\mbox{.}(2023)]%
        {BirdSQL}
\bibfield{author}{\bibinfo{person}{Jinyang Li}, \bibinfo{person}{Binyuan Hui},
  \bibinfo{person}{Ge Qu}, \bibinfo{person}{Jiaxi Yang},
  \bibinfo{person}{Binhua Li}, \bibinfo{person}{Bowen Li},
  \bibinfo{person}{Bailin Wang}, \bibinfo{person}{Bowen Qin},
  \bibinfo{person}{Ruiying Geng}, \bibinfo{person}{Nan Huo},
  \bibinfo{person}{Xuanhe Zhou}, \bibinfo{person}{Ma Chenhao},
  \bibinfo{person}{Guoliang Li}, \bibinfo{person}{Kevin Chang},
  \bibinfo{person}{Fei Huang}, \bibinfo{person}{Reynold Cheng}, {and}
  \bibinfo{person}{Yongbin Li}.} \bibinfo{year}{2023}\natexlab{}.
\newblock \showarticletitle{Can LLM Already Serve as A Database Interface? A
  BIg Bench for Large-Scale Database Grounded Text-to-SQLs}. In
  \bibinfo{booktitle}{\emph{Advances in Neural Information Processing
  Systems}}, \bibfield{editor}{\bibinfo{person}{A.~Oh},
  \bibinfo{person}{T.~Naumann}, \bibinfo{person}{A.~Globerson},
  \bibinfo{person}{K.~Saenko}, \bibinfo{person}{M.~Hardt}, {and}
  \bibinfo{person}{S.~Levine}} (Eds.), Vol.~\bibinfo{volume}{36}.
  \bibinfo{publisher}{Curran Associates, Inc.}, \bibinfo{pages}{42330--42357}.
\newblock
\urldef\tempurl%
\url{https://proceedings.neurips.cc/paper_files/paper/2023/file/83fc8fab1710363050bbd1d4b8cc0021-Paper-Datasets_and_Benchmarks.pdf}
\showURL{%
\tempurl}


\bibitem[Liu et~al\mbox{.}(2025a)]%
        {liu-etal-2025-uncovering}
\bibfield{author}{\bibinfo{person}{Hanbing Liu}, \bibinfo{person}{Haoyang Li},
  \bibinfo{person}{Xiaokang Zhang}, \bibinfo{person}{Ruotong Chen},
  \bibinfo{person}{Haiyong Xu}, \bibinfo{person}{Tian Tian},
  \bibinfo{person}{Qi Qi}, {and} \bibinfo{person}{Jing Zhang}.}
  \bibinfo{year}{2025}\natexlab{a}.
\newblock \showarticletitle{Uncovering the Impact of Chain-of-Thought Reasoning
  for Direct Preference Optimization: Lessons from Text-to-{SQL}}. In
  \bibinfo{booktitle}{\emph{Proceedings of the 63rd Annual Meeting of the
  Association for Computational Linguistics (Volume 1: Long Papers)}},
  \bibfield{editor}{\bibinfo{person}{Wanxiang Che}, \bibinfo{person}{Joyce
  Nabende}, \bibinfo{person}{Ekaterina Shutova}, {and}
  \bibinfo{person}{Mohammad~Taher Pilehvar}} (Eds.).
  \bibinfo{publisher}{Association for Computational Linguistics},
  \bibinfo{address}{Vienna, Austria}, \bibinfo{pages}{21223--21261}.
\newblock
\showISBNx{979-8-89176-251-0}
\href{https://doi.org/10.18653/v1/2025.acl-long.1031}{doi:\nolinkurl{10.18653/v1/2025.acl-long.1031}}


\bibitem[Liu et~al\mbox{.}(2025b)]%
        {liu2025logiccatchainofthoughttexttosqlbenchmark}
\bibfield{author}{\bibinfo{person}{Tao Liu}, \bibinfo{person}{Xutao Mao},
  \bibinfo{person}{Hongying Zan}, \bibinfo{person}{Dixuan Zhang},
  \bibinfo{person}{Yifan Li}, \bibinfo{person}{Haixin Liu},
  \bibinfo{person}{Lulu Kong}, \bibinfo{person}{Jiaming Hou},
  \bibinfo{person}{Rui Li}, \bibinfo{person}{YunLong Li}, \bibinfo{person}{aoze
  zheng}, \bibinfo{person}{Zhiqiang Zhang}, \bibinfo{person}{Luo Zhewei},
  \bibinfo{person}{Kunli Zhang}, {and} \bibinfo{person}{Min Peng}.}
  \bibinfo{year}{2025}\natexlab{b}.
\newblock \bibinfo{title}{LogicCat: A Chain-of-Thought Text-to-SQL Benchmark
  for Complex Reasoning}.
\newblock
\showeprint[arxiv]{2505.18744}~[cs.CL]
\urldef\tempurl%
\url{https://arxiv.org/abs/2505.18744}
\showURL{%
\tempurl}


\bibitem[Liu et~al\mbox{.}(2025c)]%
        {A_Survey_of_Text-to-SQLintheEraofLLMs}
\bibfield{author}{\bibinfo{person}{Xinyu Liu}, \bibinfo{person}{Shuyu Shen},
  \bibinfo{person}{Boyan Li}, \bibinfo{person}{Peixian Ma},
  \bibinfo{person}{Runzhi Jiang}, \bibinfo{person}{Yuxin Zhang},
  \bibinfo{person}{Ju Fan}, \bibinfo{person}{Guoliang Li}, \bibinfo{person}{Nan
  Tang}, {and} \bibinfo{person}{Yuyu Luo}.} \bibinfo{year}{2025}\natexlab{c}.
\newblock \showarticletitle{A Survey of Text-to-SQL in the Era of LLMs: Where
  are we, and where are we going?}
\newblock \bibinfo{journal}{\emph{IEEE Transactions on Knowledge and Data
  Engineering}} (\bibinfo{year}{2025}).
\newblock


\bibitem[Ma et~al\mbox{.}(2025)]%
        {Ma2025SQLR1TN}
\bibfield{author}{\bibinfo{person}{Peixian Ma}, \bibinfo{person}{Xialie
  Zhuang}, \bibinfo{person}{Chengjin Xu}, \bibinfo{person}{Xuhui Jiang},
  \bibinfo{person}{Ran Chen}, {and} \bibinfo{person}{Jian Guo}.}
  \bibinfo{year}{2025}\natexlab{}.
\newblock \showarticletitle{SQL-R1: Training Natural Language to SQL Reasoning
  Model By Reinforcement Learning}.
\newblock \bibinfo{journal}{\emph{ArXiv}}  \bibinfo{volume}{abs/2504.08600}
  (\bibinfo{year}{2025}).
\newblock
\urldef\tempurl%
\url{https://api.semanticscholar.org/CorpusID:277740929}
\showURL{%
\tempurl}


\bibitem[Nwaiwu(2025)]%
        {nwaiwu2025parameter}
\bibfield{author}{\bibinfo{person}{Steve Nwaiwu}.}
  \bibinfo{year}{2025}\natexlab{}.
\newblock \showarticletitle{Parameter-efficient fine-tuning for low-resource
  text classification: a comparative study of LoRA, IA3, and ReFT}.
\newblock \bibinfo{journal}{\emph{Frontiers in big Data}}  \bibinfo{volume}{8}
  (\bibinfo{year}{2025}), \bibinfo{pages}{1677331}.
\newblock


\bibitem[Pan et~al\mbox{.}(2026)]%
        {Pan2026EvolSQLSE}
\bibfield{author}{\bibinfo{person}{Xuanguang Pan}, \bibinfo{person}{Chongyang
  Tao}, \bibinfo{person}{Jiayuan Bai}, \bibinfo{person}{Jianling Gao},
  \bibinfo{person}{Zhengwei Tao}, \bibinfo{person}{Xiansheng Zhou},
  \bibinfo{person}{Gavin Cheung}, {and} \bibinfo{person}{Shuai Ma}.}
  \bibinfo{year}{2026}\natexlab{}.
\newblock \showarticletitle{EvolSQL: Structure-Aware Evolution for Scalable
  Text-to-SQL Data Synthesis}.
\newblock
\urldef\tempurl%
\url{https://api.semanticscholar.org/CorpusID:284543925}
\showURL{%
\tempurl}


\bibitem[Patil et~al\mbox{.}(2023)]%
        {pmlrpatil23a}
\bibfield{author}{\bibinfo{person}{Rajaswa Patil}, \bibinfo{person}{Manasi
  Patwardhan}, \bibinfo{person}{Shirish Karande}, \bibinfo{person}{Lovekesh
  Vig}, {and} \bibinfo{person}{Gautam Shroff}.}
  \bibinfo{year}{2023}\natexlab{}.
\newblock \showarticletitle{Exploring Dimensions of Generalizability and
  Few-shot Transfer for Text-to-SQL Semantic Parsing}. In
  \bibinfo{booktitle}{\emph{Proceedings of The 1st Transfer Learning for
  Natural Language Processing Workshop}} \emph{(\bibinfo{series}{Proceedings of
  Machine Learning Research}, Vol.~\bibinfo{volume}{203})},
  \bibfield{editor}{\bibinfo{person}{Alon Albalak}, \bibinfo{person}{Chunting
  Zhou}, \bibinfo{person}{Colin Raffel}, \bibinfo{person}{Deepak Ramachandran},
  \bibinfo{person}{Sebastian Ruder}, {and} \bibinfo{person}{Xuezhe Ma}} (Eds.).
  \bibinfo{publisher}{PMLR}, \bibinfo{pages}{103--114}.
\newblock
\urldef\tempurl%
\url{https://proceedings.mlr.press/v203/patil23a.html}
\showURL{%
\tempurl}


\bibitem[Patwardhan et~al\mbox{.}(2025)]%
        {patwardhan2025retrievalaugmentationdomainknowledge}
\bibfield{author}{\bibinfo{person}{Manasi Patwardhan}, \bibinfo{person}{Ayush
  Agarwal}, \bibinfo{person}{Shabbirhussain Bhaisaheb}, \bibinfo{person}{Aseem
  Arora}, \bibinfo{person}{Lovekesh Vig}, {and} \bibinfo{person}{Sunita
  Sarawagi}.} \bibinfo{year}{2025}\natexlab{}.
\newblock \bibinfo{title}{Retrieval and Augmentation of Domain Knowledge for
  Text-to-SQL Semantic Parsing}.
\newblock
\showeprint[arxiv]{2510.02394}~[cs.CL]
\urldef\tempurl%
\url{https://arxiv.org/abs/2510.02394}
\showURL{%
\tempurl}


\bibitem[Pourreza et~al\mbox{.}(2025)]%
        {Pourreza2025ReasoningSQLRL}
\bibfield{author}{\bibinfo{person}{Mohammadreza Pourreza},
  \bibinfo{person}{Shayan Talaei}, \bibinfo{person}{Ruoxi Sun},
  \bibinfo{person}{Xingchen Wan}, \bibinfo{person}{Hailong Li},
  \bibinfo{person}{Azalia Mirhoseini}, \bibinfo{person}{Amin Saberi}, {and}
  \bibinfo{person}{Sercan~{\"O}. Arik}.} \bibinfo{year}{2025}\natexlab{}.
\newblock \showarticletitle{Reasoning-SQL: Reinforcement Learning with SQL
  Tailored Partial Rewards for Reasoning-Enhanced Text-to-SQL}.
\newblock \bibinfo{journal}{\emph{ArXiv}}  \bibinfo{volume}{abs/2503.23157}
  (\bibinfo{year}{2025}).
\newblock
\urldef\tempurl%
\url{https://api.semanticscholar.org/CorpusID:277452634}
\showURL{%
\tempurl}


\bibitem[Sen et~al\mbox{.}(2020)]%
        {athena}
\bibfield{author}{\bibinfo{person}{Jaydeep Sen}, \bibinfo{person}{Chuan Lei},
  \bibinfo{person}{Abdul Quamar}, \bibinfo{person}{Fatma \"{O}zcan},
  \bibinfo{person}{Vasilis Efthymiou}, \bibinfo{person}{Ayushi Dalmia},
  \bibinfo{person}{Greg Stager}, \bibinfo{person}{Ashish Mittal},
  \bibinfo{person}{Diptikalyan Saha}, {and} \bibinfo{person}{Karthik
  Sankaranarayanan}.} \bibinfo{year}{2020}\natexlab{}.
\newblock \showarticletitle{ATHENA++: natural language querying for complex
  nested SQL queries}.
\newblock \bibinfo{journal}{\emph{Proc. VLDB Endow.}} \bibinfo{volume}{13},
  \bibinfo{number}{12} (\bibinfo{date}{July} \bibinfo{year}{2020}),
  \bibinfo{pages}{2747–2759}.
\newblock
\showISSN{2150-8097}
\href{https://doi.org/10.14778/3407790.3407858}{doi:\nolinkurl{10.14778/3407790.3407858}}


\bibitem[Shao et~al\mbox{.}(2025)]%
        {shao-etal-2025-enhancing}
\bibfield{author}{\bibinfo{person}{Zhihui Shao}, \bibinfo{person}{Shubin Cai},
  \bibinfo{person}{Rongsheng Lin}, {and} \bibinfo{person}{Zhong Ming}.}
  \bibinfo{year}{2025}\natexlab{}.
\newblock \showarticletitle{Enhancing Text-to-{SQL} with Question
  Classification and Multi-Agent Collaboration}. In
  \bibinfo{booktitle}{\emph{Findings of the Association for Computational
  Linguistics: NAACL 2025}}, \bibfield{editor}{\bibinfo{person}{Luis Chiruzzo},
  \bibinfo{person}{Alan Ritter}, {and} \bibinfo{person}{Lu~Wang}} (Eds.).
  \bibinfo{publisher}{Association for Computational Linguistics},
  \bibinfo{address}{Albuquerque, New Mexico}, \bibinfo{pages}{4340--4349}.
\newblock
\showISBNx{979-8-89176-195-7}
\href{https://doi.org/10.18653/v1/2025.findings-naacl.245}{doi:\nolinkurl{10.18653/v1/2025.findings-naacl.245}}


\bibitem[Shao et~al\mbox{.}(2024)]%
        {grpo}
\bibfield{author}{\bibinfo{person}{Zhihong Shao}, \bibinfo{person}{Peiyi Wang},
  \bibinfo{person}{Qihao Zhu}, \bibinfo{person}{Runxin Xu},
  \bibinfo{person}{Junxiao Song}, \bibinfo{person}{Xiao Bi},
  \bibinfo{person}{Haowei Zhang}, \bibinfo{person}{Mingchuan Zhang},
  \bibinfo{person}{Y.~K. Li}, \bibinfo{person}{Y. Wu}, {and}
  \bibinfo{person}{Daya Guo}.} \bibinfo{year}{2024}\natexlab{}.
\newblock \bibinfo{title}{DeepSeekMath: Pushing the Limits of Mathematical
  Reasoning in Open Language Models}.
\newblock
\showeprint[arxiv]{2402.03300}~[cs.CL]
\urldef\tempurl%
\url{https://arxiv.org/abs/2402.03300}
\showURL{%
\tempurl}


\bibitem[Team and DeepMind(2025)]%
        {gem25}
\bibfield{author}{\bibinfo{person}{Gemini Team} {and} \bibinfo{person}{Google
  DeepMind}.} \bibinfo{year}{2025}\natexlab{}.
\newblock \showarticletitle{Gemini 2.5: Pushing the Frontier with Advanced
  Reasoning, Multimodality, Long Context, and Next Generation Agentic
  Capabilities}.
\newblock \bibinfo{journal}{\emph{arXiv preprint arXiv:2507.06261}}
  (\bibinfo{year}{2025}).
\newblock
\href{https://doi.org/10.48550/arXiv.2507.06261}{doi:\nolinkurl{10.48550/arXiv.2507.06261}}


\bibitem[Vaidya et~al\mbox{.}(2025)]%
        {vaidya2025tailorsqlnl2sqltailoredquery}
\bibfield{author}{\bibinfo{person}{Kapil Vaidya}, \bibinfo{person}{Jialin
  Ding}, \bibinfo{person}{Sebastian Kosak}, \bibinfo{person}{David Kernert},
  \bibinfo{person}{Chuan Lei}, \bibinfo{person}{Xiao Qin},
  \bibinfo{person}{Abhinav Tripathy}, \bibinfo{person}{Ramesh Balan},
  \bibinfo{person}{Balakrishnan Narayanaswamy}, {and} \bibinfo{person}{Tim
  Kraska}.} \bibinfo{year}{2025}\natexlab{}.
\newblock \bibinfo{title}{TailorSQL: An NL2SQL System Tailored to Your Query
  Workload}.
\newblock
\showeprint[arxiv]{2505.23039}~[cs.DB]
\urldef\tempurl%
\url{https://arxiv.org/abs/2505.23039}
\showURL{%
\tempurl}


\bibitem[Wang et~al\mbox{.}(2024)]%
        {wang-etal-2024-improving-text}
\bibfield{author}{\bibinfo{person}{Liang Wang}, \bibinfo{person}{Nan Yang},
  \bibinfo{person}{Xiaolong Huang}, \bibinfo{person}{Linjun Yang},
  \bibinfo{person}{Rangan Majumder}, {and} \bibinfo{person}{Furu Wei}.}
  \bibinfo{year}{2024}\natexlab{}.
\newblock \showarticletitle{Improving Text Embeddings with Large Language
  Models}. In \bibinfo{booktitle}{\emph{Proceedings of the 62nd Annual Meeting
  of the Association for Computational Linguistics (Volume 1: Long Papers)}},
  \bibfield{editor}{\bibinfo{person}{Lun-Wei Ku}, \bibinfo{person}{Andre
  Martins}, {and} \bibinfo{person}{Vivek Srikumar}} (Eds.).
  \bibinfo{publisher}{Association for Computational Linguistics},
  \bibinfo{address}{Bangkok, Thailand}, \bibinfo{pages}{11897--11916}.
\newblock
\href{https://doi.org/10.18653/v1/2024.acl-long.642}{doi:\nolinkurl{10.18653/v1/2024.acl-long.642}}


\bibitem[Wei et~al\mbox{.}(2022)]%
        {Wei2022EmergentAO}
\bibfield{author}{\bibinfo{person}{Jason Wei}, \bibinfo{person}{Yi Tay},
  \bibinfo{person}{Rishi Bommasani}, \bibinfo{person}{Colin Raffel},
  \bibinfo{person}{Barret Zoph}, \bibinfo{person}{Sebastian Borgeaud},
  \bibinfo{person}{Dani Yogatama}, \bibinfo{person}{Maarten Bosma},
  \bibinfo{person}{Denny Zhou}, \bibinfo{person}{Donald Metzler},
  \bibinfo{person}{Ed~H. Chi}, \bibinfo{person}{Tatsunori Hashimoto},
  \bibinfo{person}{Oriol Vinyals}, \bibinfo{person}{Percy Liang},
  \bibinfo{person}{Jeff Dean}, {and} \bibinfo{person}{William Fedus}.}
  \bibinfo{year}{2022}\natexlab{}.
\newblock \showarticletitle{Emergent Abilities of Large Language Models}.
\newblock \bibinfo{journal}{\emph{ArXiv}}  \bibinfo{volume}{abs/2206.07682}
  (\bibinfo{year}{2022}).
\newblock
\urldef\tempurl%
\url{https://api.semanticscholar.org/CorpusID:249674500}
\showURL{%
\tempurl}


\bibitem[Xu et~al\mbox{.}({[n.\,d.]})]%
        {xulora}
\bibfield{author}{\bibinfo{person}{Ziqing Xu}, \bibinfo{person}{Hancheng Min},
  \bibinfo{person}{Lachlan~Ewen MacDonald}, \bibinfo{person}{Salma Tarmoun},
  \bibinfo{person}{Weijie~J Su}, \bibinfo{person}{Enrique Mallada}, {and}
  \bibinfo{person}{Rene Vidal}.} \bibinfo{year}{[n.\,d.]}\natexlab{}.
\newblock \showarticletitle{LoRA Provably Reduces Forgetting and Enables
  Adapter Merging in Multiclass Linear Classification}.
\newblock  (\bibinfo{year}{[n.\,d.]}).
\newblock


\bibitem[Yao et~al\mbox{.}(2025)]%
        {arcticText2SQLR1SR}
\bibfield{author}{\bibinfo{person}{Zhewei Yao}, \bibinfo{person}{Guoheng Sun},
  \bibinfo{person}{Lukasz Borchmann}, \bibinfo{person}{Zheyu Shen},
  \bibinfo{person}{Minghang Deng}, \bibinfo{person}{Bohan Zhai},
  \bibinfo{person}{Hao Zhang}, \bibinfo{person}{Ang Li}, {and}
  \bibinfo{person}{Yuxiong He}.} \bibinfo{year}{2025}\natexlab{}.
\newblock \showarticletitle{Arctic-Text2SQL-R1: Simple Rewards, Strong
  Reasoning in Text-to-SQL}.
\newblock \bibinfo{journal}{\emph{ArXiv}}  \bibinfo{volume}{abs/2505.20315}
  (\bibinfo{year}{2025}).
\newblock
\urldef\tempurl%
\url{https://api.semanticscholar.org/CorpusID:278910928}
\showURL{%
\tempurl}


\bibitem[Yu et~al\mbox{.}(2018)]%
        {spider}
\bibfield{author}{\bibinfo{person}{Tao Yu}, \bibinfo{person}{Rui Zhang},
  \bibinfo{person}{Kai Yang}, \bibinfo{person}{Michihiro Yasunaga},
  \bibinfo{person}{Dongxu Wang}, \bibinfo{person}{Zifan Li},
  \bibinfo{person}{James Ma}, \bibinfo{person}{Irene Li},
  \bibinfo{person}{Qingning Yao}, \bibinfo{person}{Shanelle Roman},
  \bibinfo{person}{Zilin Zhang}, {and} \bibinfo{person}{Dragomir Radev}.}
  \bibinfo{year}{2018}\natexlab{}.
\newblock \showarticletitle{{S}pider: A Large-Scale Human-Labeled Dataset for
  Complex and Cross-Domain Semantic Parsing and Text-to-{SQL} Task}. In
  \bibinfo{booktitle}{\emph{Proceedings of the 2018 Conference on Empirical
  Methods in Natural Language Processing}},
  \bibfield{editor}{\bibinfo{person}{Ellen Riloff}, \bibinfo{person}{David
  Chiang}, \bibinfo{person}{Julia Hockenmaier}, {and}
  \bibinfo{person}{Jun{'}ichi Tsujii}} (Eds.). \bibinfo{publisher}{Association
  for Computational Linguistics}, \bibinfo{address}{Brussels, Belgium},
  \bibinfo{pages}{3911--3921}.
\newblock
\href{https://doi.org/10.18653/v1/D18-1425}{doi:\nolinkurl{10.18653/v1/D18-1425}}


\bibitem[Zhang et~al\mbox{.}(2024a)]%
        {ICLR2024_c2ad2898}
\bibfield{author}{\bibinfo{person}{Biao Zhang}, \bibinfo{person}{Zhongtao Liu},
  \bibinfo{person}{Colin Cherry}, {and} \bibinfo{person}{Orhan Firat}.}
  \bibinfo{year}{2024}\natexlab{a}.
\newblock \showarticletitle{When Scaling Meets LLM Finetuning: The Effect of
  Data, Model and Finetuning Method}. In
  \bibinfo{booktitle}{\emph{International Conference on Learning
  Representations}}, \bibfield{editor}{\bibinfo{person}{B.~Kim},
  \bibinfo{person}{Y.~Yue}, \bibinfo{person}{S.~Chaudhuri},
  \bibinfo{person}{K.~Fragkiadaki}, \bibinfo{person}{M.~Khan}, {and}
  \bibinfo{person}{Y.~Sun}} (Eds.), Vol.~\bibinfo{volume}{2024}.
  \bibinfo{pages}{44694--44713}.
\newblock
\urldef\tempurl%
\url{https://proceedings.iclr.cc/paper_files/paper/2024/file/c2ad28981782bb62f025d2893791b629-Paper-Conference.pdf}
\showURL{%
\tempurl}


\bibitem[Zhang et~al\mbox{.}(2024b)]%
        {zhang2024finsqlmodelagnosticllmsbasedtexttosql}
\bibfield{author}{\bibinfo{person}{Chao Zhang}, \bibinfo{person}{Yuren Mao},
  \bibinfo{person}{Yijiang Fan}, \bibinfo{person}{Yu Mi},
  \bibinfo{person}{Yunjun Gao}, \bibinfo{person}{Lu Chen},
  \bibinfo{person}{Dongfang Lou}, {and} \bibinfo{person}{Jinshu Lin}.}
  \bibinfo{year}{2024}\natexlab{b}.
\newblock \bibinfo{title}{FinSQL: Model-Agnostic LLMs-based Text-to-SQL
  Framework for Financial Analysis}.
\newblock
\showeprint[arxiv]{2401.10506}~[cs.CL]
\urldef\tempurl%
\url{https://arxiv.org/abs/2401.10506}
\showURL{%
\tempurl}


\bibitem[Zhang et~al\mbox{.}(2023)]%
        {ScienceBenchmark}
\bibfield{author}{\bibinfo{person}{Yi Zhang}, \bibinfo{person}{Jan Deriu},
  \bibinfo{person}{George Katsogiannis-Meimarakis}, \bibinfo{person}{Catherine
  Kosten}, \bibinfo{person}{Georgia Koutrika}, {and} \bibinfo{person}{Kurt
  Stockinger}.} \bibinfo{year}{2023}\natexlab{}.
\newblock \showarticletitle{ScienceBenchmark: A Complex Real-World Benchmark
  for Evaluating Natural Language to SQL Systems}.
\newblock \bibinfo{journal}{\emph{Proc. VLDB Endow.}} \bibinfo{volume}{17},
  \bibinfo{number}{4} (\bibinfo{date}{Dec.} \bibinfo{year}{2023}),
  \bibinfo{pages}{685–698}.
\newblock
\showISSN{2150-8097}
\href{https://doi.org/10.14778/3636218.3636225}{doi:\nolinkurl{10.14778/3636218.3636225}}


\bibitem[Zheng et~al\mbox{.}(2024)]%
        {zheng-etal-2024-archer}
\bibfield{author}{\bibinfo{person}{Danna Zheng}, \bibinfo{person}{Mirella
  Lapata}, {and} \bibinfo{person}{Jeff Pan}.} \bibinfo{year}{2024}\natexlab{}.
\newblock \showarticletitle{Archer: A Human-Labeled Text-to-{SQL} Dataset with
  Arithmetic, Commonsense and Hypothetical Reasoning}. In
  \bibinfo{booktitle}{\emph{Proceedings of the 18th Conference of the European
  Chapter of the Association for Computational Linguistics (Volume 1: Long
  Papers)}}, \bibfield{editor}{\bibinfo{person}{Yvette Graham} {and}
  \bibinfo{person}{Matthew Purver}} (Eds.). \bibinfo{publisher}{Association for
  Computational Linguistics}, \bibinfo{address}{St. Julian{'}s, Malta},
  \bibinfo{pages}{94--111}.
\newblock
\href{https://doi.org/10.18653/v1/2024.eacl-long.6}{doi:\nolinkurl{10.18653/v1/2024.eacl-long.6}}


\bibitem[Zhong et~al\mbox{.}(2020)]%
        {evals}
\bibfield{author}{\bibinfo{person}{Ruiqi Zhong}, \bibinfo{person}{Tao Yu},
  {and} \bibinfo{person}{Dan Klein}.} \bibinfo{year}{2020}\natexlab{}.
\newblock \bibinfo{title}{Semantic Evaluation for Text-to-SQL with Distilled
  Test Suites}.
\newblock
\showeprint[arxiv]{2010.02840}~[cs.CL]
\urldef\tempurl%
\url{https://arxiv.org/abs/2010.02840}
\showURL{%
\tempurl}


\end{thebibliography}

\end{document}